\pdfoutput=1
\documentclass[11pt]{article}

\usepackage[preprint]{acl}
\usepackage{booktabs}
\usepackage{times}
\usepackage{latexsym}
\usepackage{lipsum}
\usepackage[edges]{forest}
\usepackage{hyperref}
\usepackage{tikz}
\usepackage{amsmath}
\usepackage{tabularx}
\usepackage[T1]{fontenc}
\usepackage{amssymb}

\usepackage[utf8]{inputenc}

\usepackage{microtype}

\usepackage{inconsolata}

\usepackage{graphicx}

\title{Large Language and Vision-Language Models as World Models: A Survey}

\author{
 \textbf{Azmine Toushik Wasi\textsuperscript{1,2$\dagger$}},
 \textbf{Sadia Tasneem Meem\textsuperscript{1,2}},\\
 \textbf{Riashat Islam\textsuperscript{3}}, and
 \textbf{Md Rizwan Parvez\textsuperscript{4}}
\\
\textsuperscript{1}Computational Intelligence and Operations Laboratory\\
\textsuperscript{2}Shahjalal University of Science and Technology\\
\textsuperscript{3}Microsoft AI Frontiers
\textsuperscript{4}Qatar Computing Research Institute
\\
\textsuperscript{$\dagger$}\textbf{Correspondence:} \texttt{\href{mailto:azmine32@student.sust.edu}{azmine32@student.sust.edu}}
 }
\begin{document}

\maketitle

\begin{abstract}
Recent advances have reframed Artificial Intelligence  (AI)  around world models, internal simulators that predict environmental dynamics and support general intelligence. This review surveys Large Language Models (LLMs) and Vision–Language Models (VLMs) not merely as text or vision processors, but as predictive systems capable of modeling state, causality, and dynamics. We organize the literature with a dual taxonomy: a theoretical taxonomy covering pixel-space generative simulators, latent-space predictive architectures, neuro-symbolic and code-coupled models, autoregressive foundation models, and hybrid mixtures of world models; and an application taxonomy covering autonomous driving, embodied robotics, interactive simulation and gaming, and social and agentic simulation. Synthesizing recent works, we conclude that although autoregressive transformers exhibit emergent topological and causal reasoning, robust physical world modeling requires moving beyond next-token prediction toward hybrid architectures that integrate generative diffusion models with symbolic grounding.
\end{abstract}

\section{Introduction}
The dominant deep learning paradigm has been guided by the scaling hypothesis, which links increased model size and data to improved performance \cite{minaee2025largelanguagemodelssurvey,núñezmolina2025tokenpredictionstripsworld}. However, as access to high-quality data saturates, scaling alone appears insufficient for open-ended, interactive settings that demand anticipation of environment dynamics rather than pattern completion. This limitation has renewed interest in \textit{world models} (WMs), which learn internal predictive representations to support simulation, planning, and counterfactual reasoning \cite{zhang2025stepworldmodelssurvey}.

Formally, a world model estimates environment dynamics through transition distributions of the form $P(s_{t+1}\mid s_t,a_t)$, enabling agents to evaluate futures before acting \cite{richens2025general}. While such models were historically confined to explicit simulators or low-dimensional reinforcement learning settings, recent advances in Transformers and diffusion models now allow these dynamics to be learned directly from high-dimensional text, image, and video streams \cite{feng2025surveyworldmodelsautonomous}. This shift raises fundamental questions: \textit{Do LLMs and VLMs merely encode surface correlations, or do they induce structured internal representations of state, causality, and dynamics? What architectural and representational choices distinguish genuine world modeling from reactive sequence prediction?}

In this review, we address these questions through a synthesis of recent work on LLM- and VLM-based world models, grounded in the background of $\S$~\ref{sec:BG} and $\S$~\ref{sec:LLMasWM} and the unified framework of $\S$~\ref{sec:math_unification_detailed}. We introduce a dual taxonomy: a \textit{theoretical taxonomy} ($\S$\ref{sec:Theoretical-Taxonomy}) that categorizes models by representation and learning paradigm, and an \textit{application taxonomy} ($\S$\ref{sec:Application-Taxonomy}) that organizes deployments across autonomous driving, robotics, gaming, and social simulation. 
Throughout the survey, we treat a system as an LLM/VLM-based world model only when a language or vision-language foundation model supplies or materially shapes the predictive state and dynamics used for simulation, planning, or counterfactual reasoning. Systems in which an LLM/VLM serves only as a text interface or perception module do not meet this definition; non-LLM/VLM systems discussed below are identified as architectural contrast cases.
This separation of representational foundations from deployment contexts enables systematic comparison across architectures while analyzing real-world instantiation and evaluation. Our synthesis indicates that although transformers exhibit emergent world modeling abilities, robust physical reasoning requires mechanisms beyond next-token prediction, highlighting challenges such as state persistence, physical consistency, and counterfactual reasoning.

\section{Background} \label{sec:BG}
\textbf{Foundations.}
World models originate in control theory and cognitive science, where intelligent behavior arises from internal simulation rather than direct stimulus–response mappings \cite{zhang2025stepworldmodelssurvey}. In modern AI, this corresponds to learning environment dynamics that support planning and decision-making under uncertainty \cite{richens2025general,núñezmolina2025tokenpredictionstripsworld}. Unlike standard LLM agents that map observations directly to actions, world models introduce a latent simulation space for evaluating alternative futures before execution \cite{richens2025general}. This separation between prediction and action motivates world modeling as a foundation for general intelligence \cite{thomas2025worldmodels}, reframing intelligence as inference over dynamics and counterfactual evaluation.

\noindent \textbf{Emergence, Evidence, and the Shift Toward Multimodal World Modeling.}
Debate persists over whether large pretrained models learn genuine internal representations. The \textit{stochastic parrot} hypothesis argued that LLMs primarily reproduce surface statistics without grounded understanding \cite{wikipedia_stochastic_parrot}. However, theoretical results show that neural networks can recover latent generative variables under suitable inductive biases and multi-task training \cite{zhang2025when}. Empirical studies similarly demonstrate that transformers trained on structured tasks encode explicit environment states, with causal interventions confirming their influence on predictions \cite{li2024emergentworldrepresentationsexploring,yuan2025revisiting,hazineh2023linearlatentworldmodels}. Related analyses report unsupervised grounding and alignment with environmental structure \cite{yuan2025revisiting,spies2025transformers}. Because text alone incompletely captures physical processes, recent work emphasizes multimodal systems, particularly Vision–Language Models, as stronger substrates for physical world modeling \cite{feng2025surveyworldmodelsautonomous}. Benchmarks such as WM-ABench reveal persistent gaps in motion prediction, physical consistency, and disentangled reasoning, highlighting the need for explicit latent state dynamics beyond next-token prediction \cite{gao2025do,thomas2025worldmodels,yue2025simulatingvisualworldartificial}.

\section{A Unified Mathematical Framework}
\label{sec:math_unification_detailed}

A world model can be formalized as a predictive system for a partially observable controlled dynamical process:
\begin{equation}\vspace{-1mm}
s_{t+1} \sim P(s_{t+1} \mid s_t, a_t), \quad
o_t \sim P(o_t \mid s_t),
\end{equation}
where $s_t \in \mathcal{S}$ denotes latent state, $a_t \in \mathcal{A}$ an intervention, and $o_t \in \mathcal{O}$ the observation. The transition kernel encodes causal dynamics while the observation model maps latent variables to measurable signals. Because $s_t$ is unobserved, inference occurs under partial observability.

\paragraph{Internal State Representation.}
World models introduce an internal state $z_t \in \mathcal{Z}$ approximating sufficient statistics of past observations and actions:
\begin{equation}\vspace{-1mm}
z_t = f_\theta(o_{\le t}, a_{< t}).
\end{equation}
The estimator $f_\theta$ performs belief updating, producing representations that preserve predictive information while discarding irrelevant detail. Representations may be deterministic or stochastic, continuous or discrete, and structured or unstructured, including embeddings, latent variables, token sequences, graphs, predicates, or program states. This general interface unifies neural, probabilistic, and symbolic formulations.

\paragraph{Dynamics Prediction.}
A defining component is a transition operator in representation space:
\begin{equation}\vspace{-1mm}
z_{t+1} \sim g_\theta(z_t, a_t).
\end{equation}
The dynamics model $g_\theta$ captures temporal evolution and encodes inductive biases such as continuity, causality, and controllability. It enables multi-step rollouts, counterfactual evaluation, and planning by simulating trajectories under hypothetical interventions.

\paragraph{Decoding and Grounding.}
Some models include decoders that map latent states to observations or structured variables:
\begin{equation}\vspace{-1mm}
\hat{o}_{t+1} = h_\theta(z_{t+1})
\quad \text{or} \quad
\hat{s}_{t+1} = \psi_\theta(z_{t+1}).
\end{equation}
The observation decoder $h_\theta$ supports reconstruction objectives common in generative modeling, while $\psi_\theta$ maps latent states to interpretable quantities or symbolic abstractions. Other approaches rely primarily on latent predictive consistency, treating decoding as auxiliary.

Together, inference, transition, and optional decoding define a modular framework encompassing diverse architectures. Pixel-space models optimize likelihood in observation space, latent-space models emphasize predictive sufficiency and efficiency, neuro-symbolic systems enforce structured consistency, and hybrid models integrate these principles within unified predictive architectures ($\S$~\ref{sec:adoption_paradigms}).

\definecolor{paired-light-blue}{RGB}{198, 219, 239}
\definecolor{paired-dark-blue}{RGB}{49, 130, 188}
\definecolor{paired-light-orange}{RGB}{251, 208, 162}
\definecolor{paired-dark-orange}{RGB}{230, 85, 12}
\definecolor{paired-light-green}{RGB}{199, 233, 193}
\definecolor{paired-dark-green}{RGB}{49, 163, 83}
\definecolor{paired-light-purple}{RGB}{218, 218, 235}
\definecolor{paired-dark-purple}{RGB}{117, 107, 176}
\definecolor{paired-light-gray}{RGB}{217, 217, 217}
\definecolor{paired-dark-gray}{RGB}{99, 99, 99}
\definecolor{paired-light-red}{RGB}{231, 150, 156}
\definecolor{paired-dark-red}{RGB}{131, 60, 56}

\tikzset{%
  root/.style = {align=center,text width=7cm,rounded corners=3pt, line width=0.5mm, fill=paired-light-gray!50,draw=paired-dark-gray!90,font=\LARGE},
  data_section/.style      = {align=center,text width=7cm,rounded corners=3pt, fill=paired-light-blue!50, draw=paired-dark-blue!80,   line width=0.4mm, font=\Large},
  tasks_section/.style     = {align=center,text width=7cm,rounded corners=3pt, fill=paired-light-orange!50,draw=paired-dark-orange!80, line width=0.4mm, font=\Large},
  methods_section/.style   = {align=center,text width=7cm,rounded corners=3pt, fill=paired-light-green!50, draw=paired-dark-green!80,  line width=0.4mm, font=\Large},
  eval_section/.style      = {align=center,text width=7cm,rounded corners=3pt, fill=paired-light-purple!50,draw=paired-dark-purple!80, line width=0.4mm, font=\Large},
  apps_section/.style      = {align=center,text width=7cm,rounded corners=3pt, fill=paired-light-red!45,   draw=paired-dark-red!80,    line width=0.4mm, font=\Large},
  chall_section/.style     = {align=center,text width=7cm,rounded corners=3pt, fill=paired-light-gray!50,  draw=paired-dark-gray!80,   line width=0.4mm, font=\Large},
}

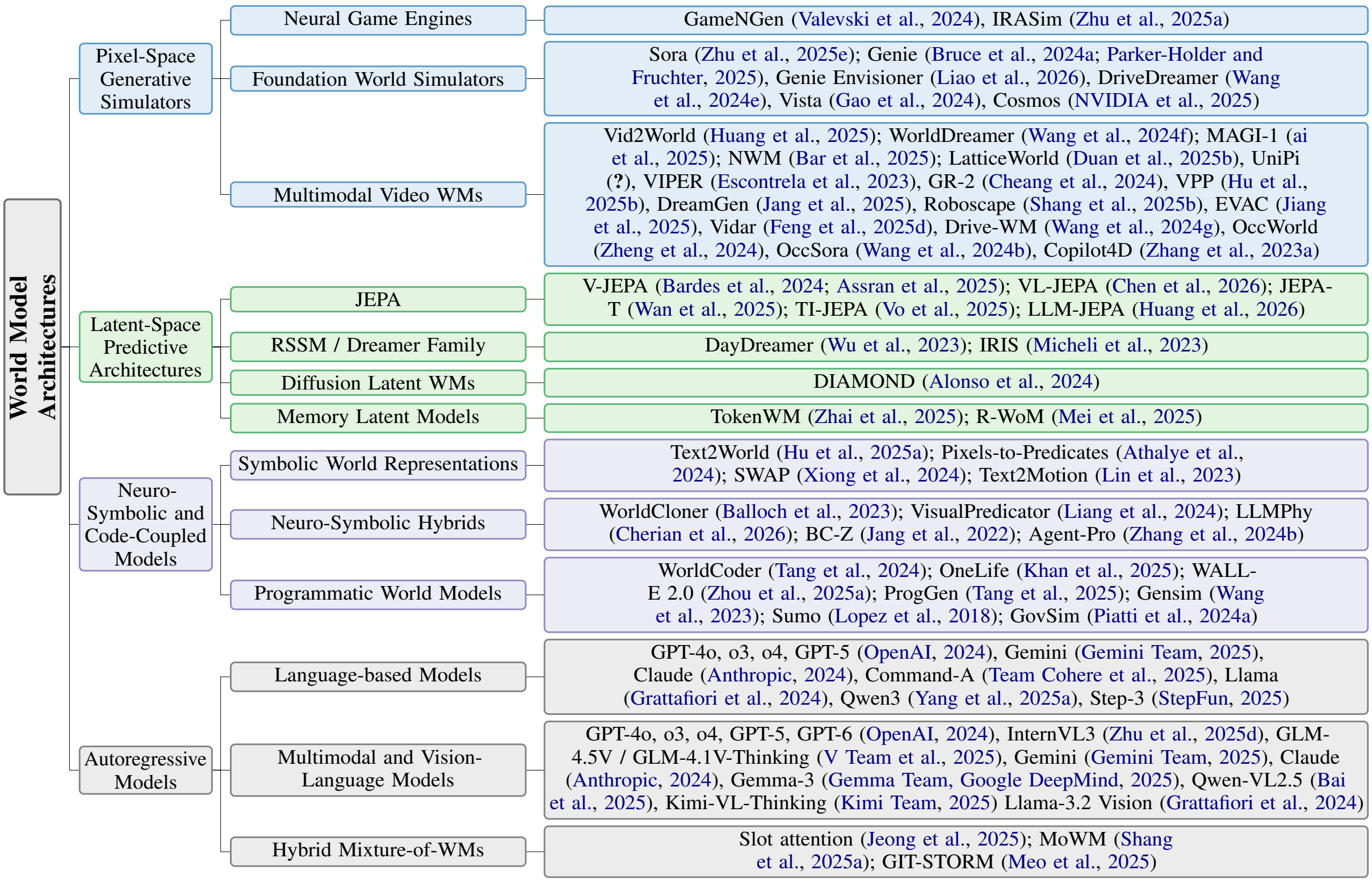
\begin{figure*}[!htbp]
\centering
\resizebox{\textwidth}{!}{
\begin{forest}
  for tree={
    forked edges,
    grow'=0,
    draw,
    rounded corners,
    node options={align=center},
    text width=2.6cm,
    s sep=4pt,
    calign=child edge,
    calign child=(n_children()+1)/2,
    l sep=12pt,
    font=\Large
  },
    [\textbf{World Model Architectures}, root, rotate=90
    % ===================== TYPE A =====================
    [Pixel-Space Generative Simulators, data_section, text width=3cm
      [Neural Game Engines, data_section
        [{GameNGen \citep{valevski2024diffusionmodelsrealtimegame}, IRASim \citep{zhu2025irasimfinegrainedworldmodel}
}, data_section, text width=20cm]
      ]
      [Foundation World Simulators, data_section
        [{Sora \citep{zhu2025soraworldsimulatorcomprehensive}; 
          Genie \citep{bruce2024geniegenerativeinteractiveenvironments,parker-holder2025genie3}, Genie Envisioner \citep{liao2025genie}, DriveDreamer \citep{wang2024drivedreamer}, Vista \citep{gao2024vista},
          Cosmos \cite{nvidia2025cosmosworldfoundationmodel}}, 
         data_section, text width=20cm]
      ]
      [Multimodal Video WMs, data_section
        [{Vid2World \citep{Huang2025Vid2WorldCV};
          WorldDreamer \citep{Wang2024WorldDreamerTG};
          MAGI-1 \citep{ai2025MAGI1AV};
          NWM \cite{11093950};
          LatticeWorld \citep{duan2025latticeworldmultimodallargelanguage}, UniPi \citep{du2023learning},
            VIPER \citep{escontrela2023videopredictionmodelsrewards},
            GR-2 \citep{cheang2024gr}, 
            VPP \citep{hu2024video},
            DreamGen \citep{jang2025dreamgen},
            Roboscape \citep{shang2025roboscapephysicsinformedembodiedworld},
            EVAC \citep{jiang2025enerverse},
            Vidar \citep{feng2025vidar},
            Drive-WM \citep{wang2024driving},
            OccWorld \citep{zheng2024occworld},
            OccSora \citep{Wang2024OccSora4O},
            Copilot4D \citep{zhang2023copilot4d}}, 
         data_section, text width=20cm]
      ]
    ]
    % ===================== TYPE B =====================
    [Latent-Space Predictive Architectures, methods_section, text width=3cm
      [JEPA, methods_section
        [{V-JEPA \cite{bardes2024vjepa,assran2025vjepa2selfsupervisedvideo}; VL-JEPA \cite{chen2026vljepajointembeddingpredictive}; JEPA-T \cite{wan2025jepatjointembeddingpredictivearchitecture}; TI-JEPA \cite{vo2025tijepainnovativeenergybasedjoint}; LLM-JEPA \cite{huang2026llmjepa}}, 
         methods_section, text width=20cm]
      ]
      [RSSM / Dreamer Family, methods_section
        [{DayDreamer \citep{wu2023daydreamer};
          IRIS \citep{micheli2023transformers}}, 
         methods_section, text width=20cm]
      ]
      [Diffusion Latent WMs, methods_section
        [{DIAMOND \citep{Alonso2024DiffusionFW}}, 
         methods_section, text width=20cm]
      ]
      [Memory Latent Models, methods_section
        [{TokenWM \citep{zhai2025recurrent};
          R-WoM \citep{mei2025rwomretrievalaugmentedworldmodel}}, 
         methods_section, text width=20cm]
      ]
    ]
    % ===================== TYPE C =====================
    [Neuro-Symbolic  and Code-Coupled Models, eval_section, text width=3cm
      [Symbolic World Representations, eval_section
        [{Text2World \citep{Hu2025Text2WorldBL};
          Pixels-to-Predicates \citep{Athalye2024FromPT};
          SWAP \citep{Xiong2024DeliberateRI};
          Text2Motion \cite{lin2023text2motion}}, 
         eval_section, text width=20cm]
      ]
      [Neuro-Symbolic Hybrids, eval_section
        [{WorldCloner \citep{Balloch2023NeuroSymbolicWM};
          VisualPredicator \citep{Liang2024VisualPredicatorLA};
          LLMPhy \citep{cherian2024llmphycomplexphysicalreasoning};
          BC-Z \cite{jang2022bc};
          Agent-Pro \cite{zhang-etal-2024-agent}}, 
         eval_section, text width=20cm]
      ]
      [Programmatic World Models, eval_section
        [{WorldCoder \citep{tang2024worldcoder};
          OneLife \citep{khan2025lifelearninferringsymbolic};
          WALL-E~2.0 \citep{zhou2025walle20worldalignment};
          ProgGen \citep{tang2025programmatic};
          Gensim \cite{wang2023gensim};
            Sumo \cite{lopez2018microscopic};
            GovSim \cite{piatti2024cooperate}}, 
         eval_section, text width=20cm]
      ]
    ]
    % ===================== TYPE E =====================
    [Autoregressive Models, chall_section, text width=3cm
      [Language-based Models, chall_section
        [{GPT-4o, o3, o4, GPT-5 \citep{openai2024gpt4ocard}, 
          Gemini \citep{geminiteam2025geminifamilyhighlycapable}, 
          Claude \citep{anthropic_claude3.5_addendum_2024}, 
          Command-A \citep{cohere2025commandaenterprisereadylarge}, 
          Llama \citep{grattafiori2024llama3herdmodels}, 
          Qwen3 \citep{yang2025qwen3technicalreport}, 
          Step-3 \citep{stepfun2025step3largeaffordablemodelsystem}}, 
         chall_section, text width=20cm]
      ]
      [Multimodal and Vision-Language Models, chall_section
        [{GPT-4o, o3, o4, GPT-5, GPT-6 \citep{openai2024gpt4ocard}, 
        InternVL3 \citep{zhu2025internvl3exploringadvancedtraining}, 
          GLM-4.5V / GLM-4.1V-Thinking \citep{vteam2025glm45vglm41vthinkingversatilemultimodal}, 
          Gemini \citep{geminiteam2025geminifamilyhighlycapable}, 
          Claude \citep{anthropic_claude3.5_addendum_2024}, 
          Gemma-3 \citep{gemma3_2025}, Qwen-VL2.5 \citep{bai2025qwen25vltechnicalreport}, 
        Kimi-VL-Thinking \cite{kimiteam2025kimivltechnicalreport}
          Llama-3.2 Vision \citep{grattafiori2024llama3herdmodels}}, 
         chall_section, text width=20cm]
      ]
      [Hybrid Mixture-of-WMs, chall_section
        [{Slot attention \citep{jeong2025objectcentric};
          MoWM \citep{shang2025mowmmixtureofworldmodelsembodiedplanning};
          GIT-STORM \citep{meo2025masked}}, 
         chall_section, text width=20cm]
      ]
    ]
  ]
\end{forest}
}
\caption{Theoretical taxonomy of world-model architectures organized by representation and prediction paradigm: (A) pixel-space generative simulators, (B) latent-space predictive architectures, (C) neuro-symbolic and code-coupled models, (D) autoregressive foundation models, and (E) hybrid mixtures of world models.}
\label{fig:theoretical-taxonomy-fig}
\end{figure*}

\section{Theoretical Taxonomy}
\label{sec:Theoretical-Taxonomy}
We classify world-model approaches by how they represent state and predict its evolution. The five categories are pixel-space generative simulators, latent-space predictive architectures, neuro-symbolic and code-coupled models, autoregressive foundation models, and hybrid mixtures of world models. The first four describe a dominant representational or predictive mechanism; hybrid mixtures couple two or more such mechanisms. Figure~\ref{fig:theoretical-taxonomy-fig} summarizes the taxonomy. This classification supports comparison of state representation, action control, causal grounding, interpretability, and long-horizon prediction.

\subsection{Pixel-Space Generative Simulators}
Pixel-space world models equate environmental simulation with high-fidelity video generation: if a model can predict future frames conditioned on past observations and actions, it implicitly approximates underlying dynamics. This paradigm is enabled by diffusion models and large autoregressive video transformers that encode large-scale visual priors from internet-scale data \cite{Huang2025Vid2WorldCV,feng2025surveyworldmodelsautonomous}. Vid2World advances this direction by \textit{causalizing} diffusion objectives, converting pretrained video generators into action-conditioned simulators \cite{Huang2025Vid2WorldCV}. However, benchmarks such as WorldPrediction reveal a persistent gap between photorealistic rollout quality and long-horizon semantic reasoning, indicating that visual fidelity does not guarantee procedural competence \cite{chen2025worldprediction}.  Some systems in this subsection, including GameNGen, are not LLM/VLM-based; we retain them as architectural contrast cases for comparing foundation-model approaches with dedicated world models.

\noindent \textbf{$\blacksquare$ Neural Game Engines.}
GameNGen represents a full replacement of a symbolic game engine with a diffusion-based simulator trained on gameplay trajectories \cite{valevski2024diffusionmodelsrealtimegame}. Through noise augmentation and iterative denoising, it mitigates autoregressive drift and sustains long rollouts. This demonstrates that structured symbolic state, including health, inventory, and agent logic, can be implicitly embedded in continuous generative weights, albeit with high computational overhead. \textit{ Neural game engines suggest that large-scale generative models can internalize discrete state transitions, but efficiency and controllability constraints limit direct transfer to real-time embodied settings.}

\noindent \textbf{$\blacksquare$ Foundation World Simulators.}
Foundation World Models such as Sora and Genie aim to extend video simulation beyond domain-specific tasks. Sora’s spacetime-patch representation improves visual coherence and object permanence, yet still exhibits failures in physical causality \cite{zhu2025soraworldsimulatorcomprehensive}. Genie introduces unsupervised latent action discovery, transforming passive video corpora into interactive environments without labeled controls \cite{bruce2024geniegenerativeinteractiveenvironments,parker-holder2025genie3}.
Cosmos \cite{nvidia2025cosmosworldfoundationmodel} introduces an open-source, video-tokenized general-purpose simulator designed specifically to be fine-tuned into customized digital twins for physical AI setups and Newton benchmark further formalizes evaluation of long-term consistency and physical invariants in such systems \cite{campbell2025newton}. \textit{ These models indicate that scaling and architectural restructuring improve temporal coherence, but robust physical reasoning requires explicit mechanisms for action grounding and invariant preservation.}

\noindent \textbf{$\blacksquare$ Multimodal Video World Modeling.}
Recent systems integrate text, vision, and action into unified simulators. WorldDreamer \cite{Wang2024WorldDreamerTG}, NWM \cite{11093950}, MAGI-1 \cite{ai2025MAGI1AV}, and Open-Sora variants \cite{li2025beyond} emphasize scalable action-conditioned prediction, while PhyT2V enhances physical plausibility via external reasoning modules \cite{Xue2024PhyT2VLI}. Systems such as WorldGen \cite{wang2025worldgentexttraversableinteractive}, Aether \cite{Team2025AetherGU},  and LatticeWorld \cite{duan2025latticeworldmultimodallargelanguage} extend simulation into structured 3D and interactive environments. Together, they illustrate the growing convergence of generative modeling with agent-centric design principles. \textit{ Multimodal simulators represent a transition from passive video prediction to action-aware world modeling, yet their effectiveness depends on how explicitly they encode persistent state, causal structure, and evaluable reasoning constraints.}

\begin{center}
\fbox{
\parbox{0.93\linewidth}{
\textbf{Reflection.}
Pixel-space models have evolved from pure video generation to action-conditioned, multimodal simulation, reflecting closer alignment with world-model principles. However, visual realism alone does not ensure causal reasoning, state persistence, or counterfactual capability. This taxonomy distinguishes methods by their degree of structured state modeling, invariant enforcement, and controllable long-horizon inference, enabling deeper cross-architecture comparison. 
}
}
\end{center}

\subsection{Latent-Space Predictive Architectures}
Latent-space models prioritize compact, task-relevant representations over explicit pixel prediction, aiming to improve efficiency while preserving predictive sufficiency. By operating in representation space, they enable faster imagination, lower latency, and more scalable planning. JEPA operationalizes this principle by predicting future representations instead of raw observations \cite{jain2025jepa,huang2026llmjepa}. Video-JEPA extends this idea through large-scale spatiotemporal masking, encouraging object-centric and motion-aware abstractions rather than texture reconstruction \cite{huang2026llmjepa}. These abstractions substantially reduce computational cost, making latent predictive models particularly attractive for robotics and embodied control \cite{morales2025crisis}.  Some latent world models discussed here, including RSSM-based systems and DIAMOND, are not LLM/VLM-based; we include them as contrast cases that clarify the benefits and limits of explicit latent dynamics.

\noindent \textbf{$\blacksquare$ Joint Embedding Predictive Architectures (JEPA).}
JEPA define latent predictive models that forecast future representations rather than reconstruct observations, emphasizing predictive sufficiency over pixel fidelity. Within the scope of LLM/VLMs, relevant variants include V-JEPA \cite{bardes2024vjepa} and its scalable extensions \cite{assran2025vjepa2selfsupervisedvideo}, as well as multimodal formulations such as VL-JEPA \cite{chen2026vljepajointembeddingpredictive}, JEPA-T \cite{wan2025jepatjointembeddingpredictivearchitecture}, TI-JEPA \cite{vo2025tijepainnovativeenergybasedjoint}, and LLM-JEPA \cite{huang2026llmjepa}, which integrate visual and language representations within predictive embedding spaces. These models demonstrate that world modeling can be achieved through joint embedding dynamics, enabling efficient long-horizon prediction without autoregressive token generation. However, their reliance on implicit decoding limits controllability and interpretability, positioning JEPA as a complementary paradigm that benefits from integration with language-based reasoning for general-purpose WMs. More details in $\S$\ref{sec:jepa-apx}.

\noindent \textbf{$\blacksquare$ Dreamer and RSSM-Based Models.}
Dreamer and related approaches employ Recurrent State-Space Models (RSSMs) to separate deterministic structure from stochastic uncertainty, enabling \textit{planning in imagination} entirely within latent space \cite{wu2023daydreamer}. This decomposition supports highly sample-efficient policy optimization while maintaining uncertainty-aware dynamics. Transformer-based variants such as IRIS replace recurrent architectures with attention mechanisms, extending temporal horizons and enhancing discrete modeling capacity \cite{micheli2023transformers}. Extensions like DeformNet further demonstrate that RSSM-style models can represent complex deformable objects with effectively infinite-dimensional latent structure \cite{Li2024DeformNetLS}. \textit{ These developments show that structured latent dynamics, combined with scalable sequence modeling, can support long-horizon control without explicit pixel-level simulation.}

\noindent \textbf{$\blacksquare$ Diffusion-Based Latent World Models.}
DIAMOND revisits the compression assumption, arguing that overly aggressive abstraction may discard subtle but policy-relevant visual signals \cite{Alonso2024DiffusionFW}. By performing latent imagination through diffusion rather than variational bottlenecks, it preserves perceptual detail while retaining model-based reinforcement learning capability. This approach illustrates a convergence between pixel-level realism and latent efficiency, suggesting that representation quality and generative fidelity can be jointly optimized. \textit{ Diffusion-based latent models bridge perceptual richness and compact dynamics, highlighting that effective world models require balanced compression rather than maximal abstraction.}

\noindent \textbf{$\blacksquare$ Memory Latent Models.}
TokenWM enhances recurrent latent architectures with tokenized state representations and attention-based memory, improving scalability and long-horizon reasoning \cite{zhai2025recurrent}. R-WoM further integrates retrieval-augmented procedural knowledge, strengthening performance in extended planning and software-like environments \cite{mei2025rwomretrievalaugmentedworldmodel}. These memory mechanisms address limitations in fixed-capacity latent states by enabling structured information accumulation across time. \textit{ As temporal horizons expand, persistent memory and retrieval become essential complements to compact latent dynamics, enabling more robust planning and cross-context generalization.}

\begin{center}
\fbox{
\parbox{0.93\linewidth}{
\textbf{Reflection.}
In the context of LLM/VLMs as world models, latent-space approaches show that predictive state learning, rather than observation reconstruction, is central to scalable reasoning. Progress depends on structured uncertainty, temporal abstraction, and stable long-horizon imagination. This shift reframes compression as a mechanism for learning causally organized internal dynamics that enable planning and control.
}
}
\end{center}

\subsection{Neuro-Symbolic and Code-Coupled WMs}
Symbolic world models represent dynamics as predicates, graphs, or executable programs to improve interpretability and logical consistency. We distinguish symbolic, neuro-symbolic, programmatic, and hybrid systems by the form of their state representation and by how their transition is computed (Table~\ref{tab:structure-groups}). Text2World demonstrates LLM-based synthesis of PDDL-style domains, though consistency often requires agentic refinement \cite{Hu2025Text2WorldBL}, while Pixels-to-Predicates enables zero-shot planning via symbolic state extraction \cite{Athalye2024FromPT} and SWAP enforces reliability through entailment-based constraints \cite{Xiong2024DeliberateRI}. Neuro-symbolic systems further integrate symbolic transitions with neural perception, as in WorldCloner \cite{Balloch2023NeuroSymbolicWM} and VisualPredicator \cite{Liang2024VisualPredicatorLA}, while analysis-by-synthesis approaches such as LLMPhy combine LLM priors with differentiable physics \cite{cherian2024llmphycomplexphysicalreasoning}. Programmatic models including OneLife \cite{khan2025lifelearninferringsymbolic}, WALL-E 2.0 \cite{zhou2025walle20worldalignment}, React \cite{yao2023react}, WorldCoder \cite{tang2024worldcoder}, GIF-MCTS \cite{dainese2024generating}, and ProgGen \cite{tang2025programmatic} encode dynamics as executable code, enabling transparent counterfactual simulation at the cost of increased synthesis complexity.

\begin{center}
\fbox{
\parbox{0.93\linewidth}{
\textbf{Reflection.}
These results indicate that increasing structural explicitness improves causal controllability, interpretability, and counterfactual reasoning, but shifts complexity toward representation design and program synthesis. More broadly, they suggest that scalable world modeling will require hybrid architectures that balance symbolic rigor with neural flexibility.
}
}
\end{center}

\subsection{Autoregressive Models}
Autoregressive architectures underpin modern LLMs, where next-token prediction induces internal representations of structure, causality, and temporal dynamics. Although developed for language generation, evidence suggests sufficiently large models can encode latent state abstractions resembling simplified world models.

\noindent \textbf{$\blacksquare$ Language-based Models.}
Representative text models include GPT-4o, o3, o4, and GPT-5 \cite{openai_o3_o4mini_2025,openai2024gpt4ocard}, Gemini \cite{geminiteam2025geminifamilyhighlycapable}, Claude \cite{anthropic_claude3.5_addendum_2024}, Command-A \cite{cohere2025commandaenterprisereadylarge}, and open-weight Llama models \cite{grattafiori2024llama3herdmodels}. Additional systems include Qwen3 \cite{yang2025qwen3technicalreport} and mixture-of-experts architectures such as Step-3 \cite{stepfun2025step3largeaffordablemodelsystem}, which exhibit strong generative reasoning and structured prediction abilities.

\noindent \textbf{$\blacksquare$ Multimodal and Vision-Language Models.}
These models form a spectrum from general-purpose systems trained across text, image, audio, or video to systems specialized for visual input with language supervision. Their placement on this spectrum is more informative than a strict boundary: models such as InternVL3 and Qwen-VL2.5 combine visual specialization with broader multimodal capabilities. Representative systems include GPT-4o, GPT-5, GPT-6,  Gemini, Claude, InternVL3, GLM-4.5V, Gemma-3, Qwen-VL2.5, Kimi-VL-Thinking, and Llama-3.2 Vision \cite{openai_o3_o4mini_2025,openai2024gpt4ocard,geminiteam2025geminifamilyhighlycapable,anthropic_claude3.5_addendum_2024,zhu2025internvl3exploringadvancedtraining,vteam2025glm45vglm41vthinkingversatilemultimodal,gemma3_2025,bai2025qwen25vltechnicalreport,kimiteam2025kimivltechnicalreport,grattafiori2024llama3herdmodels}. For this survey, their world-modeling relevance depends on whether they track state and predict outcomes across observations, rather than on modality labels alone.

\subsection{Hybrid Mixtures of World Models}
Hybrid mixtures combine distinct state representations or transition mechanisms rather than relying on one representational substrate. Object-centric models use slot attention to decompose scenes into structured entities \cite{jeong2025objectcentric}, while MoWM combines pixel and latent dynamics \cite{shang2025mowmmixtureofworldmodelsembodiedplanning} and GIT-STORM couples discrete and continuous state transitions \cite{meo2025masked}. In the unified framework, these systems factorize the state as multiple components and exchange information across them through the coupling function $\phi$. This design can preserve perceptual detail while supporting compact prediction or structured reasoning, but it adds coordination and training complexity. The key comparison is therefore whether cross-representation coupling improves controllability and long-horizon consistency enough to justify that cost.

\begin{center}
\fbox{
\parbox{0.93\linewidth}{
\textbf{Reflection.}
Together, these autoregressive, multimodal, and vision–language architectures provide an empirical basis for assessing whether next-token prediction can approximate key properties of world models, including latent state tracking, multimodal grounding, and predictive reasoning.
}
}
\end{center}

\textbf{Reflection on Theoretical Approaches.}
Across paradigms, a clear pattern emerges: realism alone does not guarantee understanding, and abstraction alone sacrifices grounding. The field is converging toward hybrid architectures that combine generative perception, latent prediction, symbolic structure, and retrieval-based grounding. World models are no longer monolithic simulators, but modular cognitive systems, each component optimized for a different aspect of reasoning about the future.

\section{Application Taxonomy}
\label{sec:Application-Taxonomy}
\begin{figure*}[t]
\centering
\resizebox{\textwidth}{!}{
\begin{forest}
  for tree={
    forked edges,
    grow'=0,
    draw,
    rounded corners,
    node options={align=center},
    text width=2.6cm,
    s sep=4pt,
    calign=child edge,
    calign child=(n_children()+1)/2,
    l sep=12pt,
    font=\Large
  },
  % [{World Models: \textbf{Application Taxonomy}, root, rotate=90, text width=13cm, minimum height=1.6cm
[\textbf{World Model Applications}, root, rotate=90, text width=13cm,
    % Domain A
    [Autonomous Driving, domain_section, domainA,text width=4cm
      [Generative Video \& Scenario Simulation, domainA
        [{GAIA-1 \citep{hu2023gaia}, DriveDreamer \citep{zhao2024drivedreamer2llmenhancedworldmodels}, StreamingT2V \citep{henschel2025streamingt2v}, UniWorld \citep{min2023uniworld},Streetscapes \citep{deng2024streetscapes}, Pandora \citep{xiang2024pandora}, Deepverse \citep{chen2025deepverse4dautoregressivevideo}, Drive-WM \citep{wang2024driving}, OccSora \citep{wang2024occsora4doccupancygeneration}, Vista \citep{gao2024vista}}, domainA, text width=19cm]
      ]
      [Occupancy \& 3D \\Geometric Models, domainA
        [{Copilot4D \citep{zhang2024copilot4dlearningunsupervisedworld}, OccWorld \citep{zheng2024occworld}, OccSora \citep{Wang2024OccSora4O}, PointNet \citep{qi2017pointnetdeeplearningpoint}
        , SpatialLM \citep{mao2025spatiallmtraininglargelanguage}
         BEVFormer \citep{10791908}
        , Transfusion \citep{bai2022transfusionrobustlidarcamerafusion}
        , Copilot4D \citep{zhang2024copilot4dlearningunsupervisedworld}}, domainA, text width=19cm]
      ]
      [Integrated Planning \& Simulation, domainA
        [{DrivingGPT \citep{Chen2024DrivingGPTUD}, NWM \citep{11093950}, ImagiDrive \citep{li2025imagidriveunifiedimaginationandplanningframework},
        UniAD \cite{feng2024roadportabilitycompressingendtoend}, TOKEN \cite{tian2024tokenizeworldobjectlevelknowledge}, OmniDrive \cite{9363560}, SUMO \cite{lopez2018microscopic}, Metadrive \cite{9829243}, Trafficbots \cite{zhang2023trafficbotsworldmodelsautonomous}, Waymax \cite{gulino2023waymaxaccelerateddatadrivensimulator}, CityGPT \cite{feng2025citygpt}, UrbanLLaVA \cite{feng2025urbanllava}, GeoLLM \cite{manvi2023geollm}, AgentMove \cite{feng2025agentmove}, PIGEON \cite{lan2025open},ACT-Bench \cite{arai2025actbench}}, domainA, text width=19cm]
      ]
    ]
    % Domain B
    [Embodied Robotics, domain_section, domainB,text width=4cm
      [Imagination-Driven Planning, domainB
        [{RADI \citep{zuo2025radi}, UniSim \citep{yang2023learning}
, VideoDecision \citep{yang2024video}
, iVideoGPT \citep{wu2024ivideogpt}
, PEEKABOO \citep{jain2024peekaboo}
UniPi \citep{du2023learning}
, VIPER \citep{escontrela2023videopredictionmodelsrewards}
, VPP \citep{hu2024video}}, domainB, text width=19cm]
      ]
      [Generalist Pre-trained Models, domainB
        [{WPT \citep{zhao2025generalist}, TrajWorld \citep{yin2025trajectory}, Cosmos \citep{nvidia2025cosmosworldfoundationmodel}, 3D-VLA \citep{zhen20243d}
, LWM \citep{liu2024world}
, GR-2 \citep{cheang2024gr}
, DreamGen \citep{jang2025dreamgen}
, Roboscape \citep{shang2025roboscapephysicsinformedembodiedworld}
, EVAC \citep{jiang2025enerverse}}, domainB, text width=19cm]
      ]
      [Hierarchical \& Latency-Aware Architectures, domainB
        [{PWTF \citep{ning2025promptingfutureopenworldmodel}, Aesop \citep{sinha2024realtimeanomalydetectionreactive}, Text2Motion \citep{lin2023text2motion}
, Genie Envisioner \citep{liao2025genie}}, domainB, text width=19cm]
      ]
      [Online \& Implicit Learning, domainB
        [{DayDreamer \citep{wu2023daydreamer}, FLARE \citep{Zheng2025FLARERL}, Reward-free IL \citep{li2025rewardfree}, SWIM \citep{mendonca2023structured}
, RoboCraft \citep{shi2024robocraft}}, domainB, text width=19cm]
      ]
      [Knowledge-Augmented \& Cross-Embodiment Models, domainB
        [{RAWM \citep{yang-etal-2025-efficient}, X-Mobility \citep{Liu2024XMOBILITYEG}, BC-Z \citep{jang2022bc}
, Gensim \citep{wang2023gensim}
, CoSTAR \citep{agha2021nebula}
, OpenEQA \citep{majumdar2024openeqa}}, domainB, text width=19cm]
      ]
    ]
    % Domain C
    [Interactive Simulation \& Gaming, domain_section, domainC,text width=4cm
      [Latent Action Spaces, domainC
        [{Genie \citep{bruce2024genie}, Yume \citep{mao2025yumeinteractiveworldgeneration}}, domainC, text width=19cm]
      ]
      [Code-Based Procedural WMs, domainC
        [{Voyager \citep{wang2024voyager}}, domainC, text width=19cm]
      ]
      [Cross-Modal Design Agents, domainC
        [{CARD \citep{zeng2025card}, Genie \cite{bruce2024genie}}, domainC, text width=19cm]
      ]
      [Physical Interaction Modeling, domainC
        [{HuWo \citep{zheng2025huwo}, Roboscape \citep{shang2025roboscapephysicsinformedembodiedworld}
, TesserAct \citep{zhen2025tesseractlearning4dembodied}
, Aether \citep{aetherteam2025aethergeometricawareunifiedworld}}, domainC, text width=19cm]
      ]
    ]
    % Domain D
    [Social and Agentic Simulation, domain_section, domainD,text width=4cm
      [ Agents with Memory \& Reflection, domainD
        [{Stanford Generative Agents \citep{Park2023GenerativeAI},AI Town \cite{park2023generativeagentsinteractivesimulacra}, AgentGroupChat \cite{gu2024agentgroupchatinteractivegroupchat}}, domainD, text width=19cm]
      ]
      [Structured Social Reasoning, domainD
        [{SWM \citep{zhou2025socialworldmodels}, Agent-Pro \citep{zhang-etal-2024-agent}
, GovSim \citep{piatti2024cooperatecollapseemergencesustainable}}, domainD, text width=19cm]
      ]
      [Large-Scale Population Simulation, domainD
        [{SocioVerse \citep{zhang2025socioverseworldmodelsocial}, Project Sid \cite{al2024projectsidmanyagentsimulations}
, AgentSociety \citep{piao2025agentsocietylargescalesimulationllmdriven}
, SocioVerse \citep{zhang2025socioverseworldmodelsocial}
, YuLan-OneSim \citep{wang2025yulanonesim}
, OASIS \citep{yang2025oasis}}, domainD, text width=19cm]
      ]
      [Multi-Agent Dynamics \& Scalability, domainD
        [{Transformer-based MARL \citep{zhang2025decentralized}}, domainD, text width=19cm]
      ]
      [Web-Based Agent Simulation, domainD
        [{WebDreamer \citep{gu2025llmsecretlyworldmodel}, WMA \citep{chae2025webagentsworldmodels}, WebEvolver \citep{fang2025webevolverenhancingwebagent}}, domainD, text width=19cm]
      ]
    ]
    % Domain E
    % [Medical and Biological Systems, domain_section, domainE,text width=4cm
    %   [Disease \& Treatment Simulation, domainE
    %     [{CLARITY \citep{Ding2025CLARITYMW}}, domainE, text width=19cm]
    %   ]
    %   [Molecular and Drug Discovery Modeling, domainE
    %     [{MF-LAL \citep{Eckmann2024MFLALDC}}, domainE, text width=19cm]
    %   ]
    %   [Code Execution \& Scientific Reasoning, domainE
    %     [{CWM \citep{faircodegenteam2025cwmopenweightsllmresearch}, MM-Agent \citep{Liu2025MMAgentLA}}, domainE, text width=19cm]
    %   ]
    %   [Structured Deliberate Reasoning, domainE
    %     [{SWAP \citep{xiong2025deliberatereasoninglanguagemodels}}, domainE, text width=19cm]
    %   ]
    % ]
  ]
\end{forest}
}
\vspace{-4pt} 
\caption{Application taxonomy of world-model applications across four areas: (A) autonomous driving, (B) embodied robotics, (C) interactive simulation and gaming, and (D) social and agentic simulation.}
\label{fig:application-taxonomy-fig}
\vspace{-10pt} 
\end{figure*}
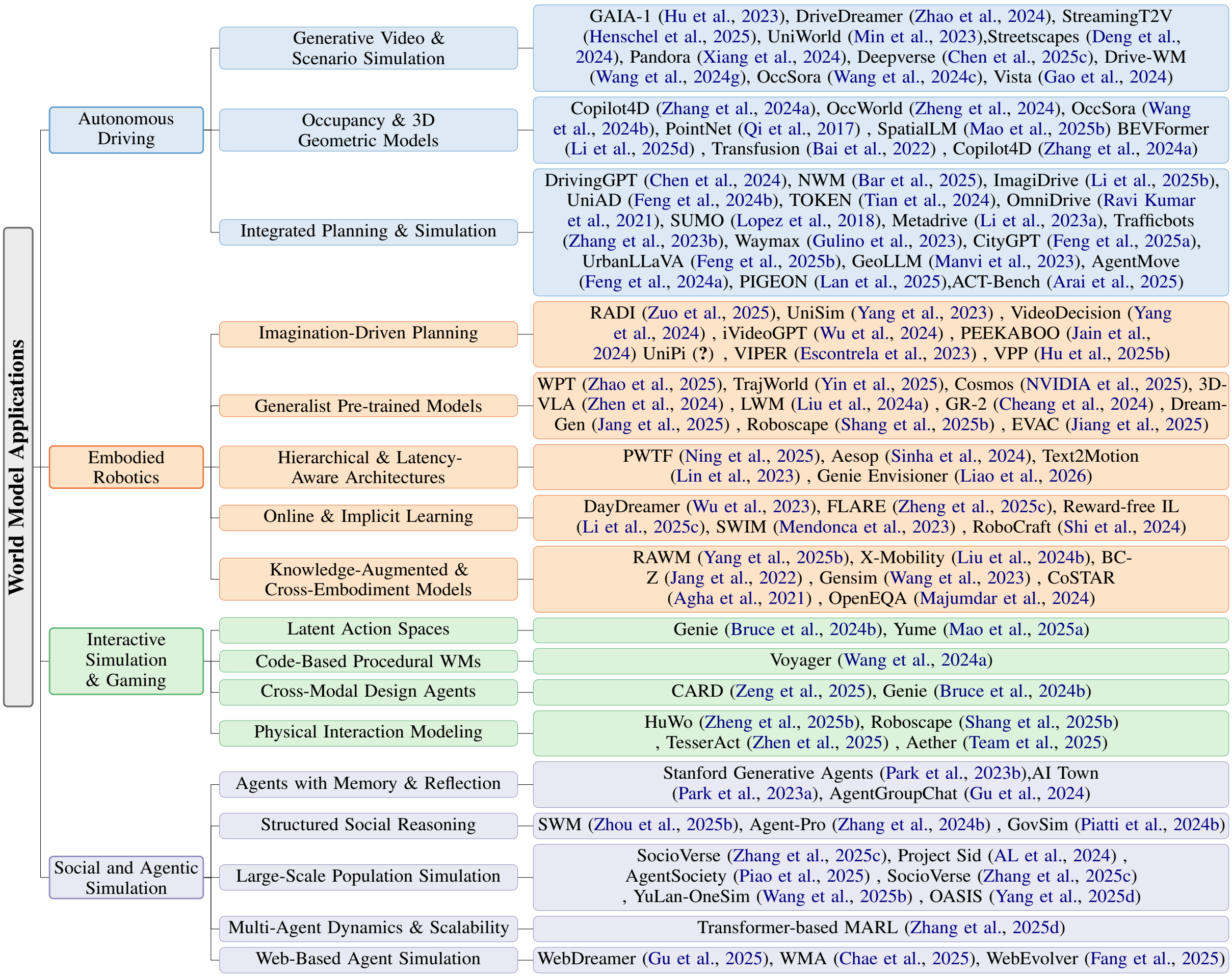

World models serve different purposes across application domains, each with its own operational constraints. We organize the applications discussed in the main text into four domains: autonomous driving, embodied robotics, interactive simulation and gaming, and social and agentic simulation (Figure~\ref{fig:application-taxonomy-fig}). The taxonomy separates deployment setting from model architecture, allowing a system to have both an architectural category and an application category.

\tikzset{
  root/.style = {align=center,text width=13cm,rounded corners=3pt, line width=0.5mm, fill=paired-light-gray!50,draw=paired-dark-gray!90,font=\LARGE},
  domain_section/.style = {align=center,text width=4cm,rounded corners=3pt, line width=0.4mm, font=\Large},
  domainA/.style = {fill=paired-light-blue!60, draw=paired-dark-blue!80,text width=8cm},
  domainB/.style = {fill=paired-light-orange!60, draw=paired-dark-orange!80,text width=8cm},
  domainC/.style = {fill=paired-light-green!60, draw=paired-dark-green!80,text width=8cm},
  domainD/.style = {fill=paired-light-purple!60, draw=paired-dark-purple!80,text width=8cm},
  domainE/.style = {fill=paired-light-red!60, draw=paired-dark-red!80,text width=8cm},
}

\subsection{Autonomous Driving}
Autonomous driving exemplifies a high-stakes setting where safety, geometric fidelity, and action-conditioned prediction must align. World models in this domain increasingly transition from auxiliary perception modules to core components of planning, validation, and closed-loop simulation.

\noindent \textbf{$\blacksquare$ Generative Video and Scenario Simulation.} GAIA-1 \cite{hu2023gaia} introduces large-scale multimodal transformers for generating future driving scenarios from video, text, and actions, enabling rare-event training. DriveDreamer \cite{zhao2024drivedreamer2llmenhancedworldmodels} complements this direction using diffusion-based prediction to model structured traffic dynamics.

\noindent \textbf{$\blacksquare$ Occupancy and 3D Geometric Models.} To improve physical plausibility, occupancy-based models such as Copilot4D \cite{zhang2024copilot4dlearningunsupervisedworld}, OccWorld \cite{zheng2024occworld}, and OccSora \cite{Wang2024OccSora4O} predict future 3D voxel states, directly supporting motion planning under geometric constraints \cite{ding2025understandingworldpredictingfuture}.

\noindent \textbf{$\blacksquare$ Integrated Planning and Simulation.} DrivingGPT \cite{Chen2024DrivingGPTUD} and ImagiDrive \cite{li2025imagidriveunifiedimaginationandplanningframework} unify trajectory generation and scenario simulation within autoregressive frameworks, emphasizing iterative, action-conditioned refinement, while NWM \cite{11093950} enable dynamic constraint evaluation by simulating and ranking trajectories. In terms of evaluation, ACT-Bench \cite{arai2025actbench} establishes rigorous evaluation protocols focusing on how faithfully simulators follow motion instructions, underscoring the shift from visual realism to actionable accuracy.

\begin{center}
\fbox{
\parbox{0.93\linewidth}{
\textbf{Reflection.}
Across approaches, the field is shifting from visually plausible rollout generation toward geometry-aware, action-conditioned simulation. The central analytical progression is from pixel fidelity to structured state prediction, where robustness is determined less by realism and more by consistency under intervention and long-horizon planning.
}
}
\end{center}

\subsection{Embodied Robotics}
Robotics imposes strict latency, safety, and generalization constraints, requiring world models that support real-time decision-making in physically grounded environments.

\noindent \textbf{$\blacksquare$ Imagination-Driven Planning.} RADI \cite{zuo2025radi} uses LLM-based simulation of action outcomes with self-reflection to prevent costly failures in safety-critical tasks.

\noindent \textbf{$\blacksquare$ Generalist Pre-trained Models.} WPT \cite{zhao2025generalist} and TrajWorld \cite{yin2025trajectory} scale across embodiments via large datasets and flexible architectures, enabling cross-task transfer beyond fixed pipelines. Cosmos \cite{nvidia2025cosmosworldfoundationmodel} further democratizes cross-task transfer by providing open-weight digital twins that can be efficiently fine-tuned to solve complex physical problems across diverse downstream environments.

\noindent \textbf{$\blacksquare$ Hierarchical and Latency-Aware Designs.} PWTF \cite{ning2025promptingfutureopenworldmodel} and Aesop \cite{sinha2024realtimeanomalydetectionreactive} decouple fast reactive control from slower deliberative reasoning to satisfy real-time constraints.

\noindent \textbf{$\blacksquare$ Online and Implicit Learning.} DayDreamer \cite{wu2023daydreamer}, FLARE \cite{Zheng2025FLARERL}, and reward-free imitation methods \cite{li2025rewardfree} demonstrate latent-space adaptation and predictive alignment without heavy supervision.

\noindent \textbf{$\blacksquare$ Knowledge-Augmented and Cross-Embodiment Models.} RAWM \cite{yang-etal-2025-efficient} and X-Mobility \cite{Liu2024XMOBILITYEG} incorporate retrieval and zero-shot transfer, advancing toward universal robotic representations.

\begin{center}
\fbox{
\parbox{0.93\linewidth}{
\textbf{Reflection.}
Robotics highlights that world models must operate under strict temporal and safety constraints. The dominant trend is hierarchical integration, where compact latent prediction, memory, and retrieval are combined with fast control loops, revealing that scalability in robotics depends on latency-aware structure rather than model size alone.
}
}
\end{center}

\vspace{-2mm}
\subsection{Interactive Simulation and Gaming}
Interactive simulation positions world models as programmable engines for perception, physics, and user-driven generation. Genie \cite{bruce2024geniegenerativeinteractiveenvironments} and Yume \cite{mao2025yumeinteractiveworldgeneration} learn latent action spaces from video to enable controllable environment generation, while code-based approaches (Voyager \cite{wang2024voyager}) show that executable programs can outperform pixel prediction in structured settings. Cross-modal agents like CARD integrate text, geometry, and domain knowledge for spatial design \cite{zeng2025card}, and physical interaction models including HuWo \cite{zheng2025huwo} and Roboscape \cite{shang2025roboscapephysicsinformedembodiedworld} explicitly model dynamics in environments.

\begin{center}
\fbox{
\parbox{0.93\linewidth}{
\textbf{Reflection.}
WMs increasingly function as controllable generative engines rather than passive predictors, shifting to unified simulations where latent actions, code, and multimodal inputs jointly govern environment evolution.
}
}
\end{center}

\subsection{Social and Agentic Simulation}
Social world models focus on multi-agent interaction, memory, and emergent collective behavior. Generative Agents integrate memory, reflection, and planning to produce coherent social dynamics \cite{Park2023GenerativeAI}, while structured approaches such as SWM incorporate relational and theory-of-mind representations to improve interaction modeling \cite{zhou2025socialworldmodels}. At scale, SocioVerse enables population-level simulation with millions of agents for societal forecasting \cite{zhang2025socioverseworldmodelsocial}, and transformer-based decentralized architectures address scalability in multi-agent reinforcement learning through structured aggregation of local dynamics \cite{zhang2025decentralized}. Extensions to digital environments, including WebDreamer \cite{gu2025llmsecretlyworldmodel}, WMA \cite{chae2025webagentsworldmodels}, and WebEvolver \cite{fang2025webevolverenhancingwebagent}, demonstrate world modeling in web-based ecosystems.

\begin{center}
\fbox{
\parbox{0.93\linewidth}{
\textbf{Reflection.}
Social simulation works show that world models increasingly encode not only physical dynamics but also beliefs, memory, and coordination across agents. More broadly, they indicate a convergence between world modeling and multi-agent cognitive systems, where scalability depends on structured interaction and persistent agent-level state.
}
}
\end{center}

Despite domain differences, world models converge toward multi-modality, action conditioning, memory, and structured state for closed-loop reasoning. Progress increasingly depends on persistent state, constraint enforcement, and intervention simulation rather than perceptual realism. These trends indicate that next-generation LLMs and VLMs as World Models will center on explicit simulation loops, scalable representations, and evaluation based on causal fidelity.

\section{Discussion}

\subsection{Current Challenges}
World models face several challenges that limit reliable deployment in embodied systems. \textbf{Inference latency} remains a constraint, as large LLMs and diffusion simulators often exceed real-time requirements; robotic control may require sub-100\,ms responses while cloud inference can exceed 500\,ms \cite{10819383}. \textbf{Hallucination and counterfactual reasoning} present another difficulty: planning requires generating hypothetical states, yet these must remain physically and environmentally consistent \cite{yang2025eligibilityllmscounterfactualreasoning}. \textbf{Data scarcity} further limits supervised scaling because embodied datasets are costly; recent work therefore learns latent dynamics from large unlabeled video corpora, such as Genie-style approaches \cite{bruce2024geniegenerativeinteractiveenvironments}, though aligning latent actions with real-world causality remains unresolved. \textbf{Security and safety} risks also arise when world models control physical agents, as trojan and backdoor attacks can manipulate robotic policies, motivating security-aware training and deployment \cite{Wang2024TrojanRobotPB}. Lastly, \textbf{Evaluation} remains underdeveloped: standard pixel-level metrics fail to capture causal, temporal, and action-grounded reasoning, motivating semantics-aware evaluators and relational benchmarks. More details in Appendix \ref{sec:appendix_challenges}.

\subsection{Reflections and Future Outlook}
Progress requires joint advances across architecture, learning efficiency, robustness, and evaluation. \textbf{Hybrid Architectures} that integrate symbolic constraints with neural generative models can enhance physical consistency while preserving counterfactual flexibility. \textbf{Efficient Learning} through large-scale self-supervised training on unlabeled video data is essential to address data bottlenecks and improve generalization. \textbf{Security-Aware Design} must embed adversarial robustness and backdoor resistance into training and deployment to ensure trustworthy operation. \textbf{Multimodal Evaluation} based on relational, temporal, and counterfactual benchmarks is necessary to measure true world-model fidelity and guide systematic improvement. Together, these directions position world models as scalable, secure, and rigorously evaluated systems for embodied intelligence and complex interactive environments. More details in Appendix \ref{sec:appendix_outlook}.

\section{Conclusion}
World models have evolved from theoretical constructs to systems enabling causal reasoning across domains. Pixel-space, latent predictive, neuro-symbolic and code-coupled, autoregressive, and hybrid mixture approaches offer different trade-offs in state representation, controllability, and predictive fidelity. Future progress lies in unifying these paradigms into foundation world models for coherent reasoning about environments. While autoregressive transformers exhibit emergent causal structure, robust modeling requires moving beyond next-token prediction toward hybrid architectures integrating generative methods with symbolic grounding for improved interpretability and effectiveness.

\section*{Limitations}
While this review comprehensively covers recent advances in large language models (LLMs) and vision-language models (VLMs) as world models, the rapid pace of AI research means some of the latest developments may not be fully captured. However, by distilling broad trends and identifying critical challenges, this work provides a structured conceptual framework to unify diverse strands of research. The comparative, cross-domain approach highlights shared opportunities and domain-specific constraints, offering a foundation for future integrative advances.

As a review paper, this work focuses on synthesis and conceptual organization rather than new experiments, empirical validation, benchmarking studies, or technical implementations. Consequently, experimental comparisons, quantitative evaluations, and system-level performance analyses are outside the scope of this article. Our goal is to provide theoretical clarity and structured taxonomy rather than introduce new datasets, algorithms, or benchmark results.

\bibliography{work}

\appendix

\section{Motivation and Justification of the Dual Taxonomy}
\label{sec:dual_taxonomy_justification}
We introduce a dual taxonomy to disentangle representational design from deployment context, reflecting the core observation that advances in model architecture do not map directly onto downstream performance. World models differ primarily in how they represent state and dynamics, yet they are evaluated across heterogeneous application settings with distinct constraints, data regimes, and safety requirements. Separating these dimensions enables a structured comparison of learning paradigms while independently analyzing real-world instantiation, evaluation protocols, and system-level integration.

The \textbf{Theoretical Taxonomy} organizes models by representational substrate and predictive mechanism. \textit{Pixel-Space Generative Simulators} model dynamics directly in observation space, emphasizing reconstruction fidelity and visual realism. \textit{Latent-Space Predictive Architectures} learn compact state representations with explicit transition operators, prioritizing predictive sufficiency and multi-step rollout consistency. \textit{Neuro-Symbolic and Code-Coupled World Models} integrate structured representations or executable programs to enhance causal traceability, logical constraints, and counterfactual simulation. \textit{Hybrid Mixture-of-World-Models} combine complementary inductive biases, such as object-centric modules, discrete-continuous state mixing, or parallel pixel-latent pathways, to balance abstraction and expressivity. Finally, \textit{Autoregressive Models} are included as a foundational paradigm, as next-token prediction can implicitly induce predictive structure and latent state tracking, providing a baseline for evaluating whether explicit world-model components are necessary or beneficial.

The \textbf{Application Taxonomy} categorizes deployment domains according to operational requirements rather than model architecture. \textit{Autonomous Driving} and \textit{Embodied Robotics} impose strict real-time, safety-critical, and physical consistency constraints. \textit{Interactive Simulation and Gaming} emphasizes controllable environment generation, long-horizon coherence, and user interaction. \textit{Social and Agentic Simulation} focuses on multi-agent reasoning, behavioral modeling, and strategic interaction. \textit{Medical and Biological Systems} require causal interpretability, uncertainty calibration, and decision support under high-stakes conditions. By organizing applications separately from model design, we avoid conflating architectural capability with domain-specific performance.

Together, the dual taxonomy provides a two-dimensional analytical framework: one axis captures how world models are constructed, and the other captures where they are deployed. This structure supports cross-cutting comparison, clarifies shared methodological foundations across domains, and highlights gaps between theoretical modeling advances and application-level robustness. It thereby enables systematic analysis of representational trade-offs, evaluation standards, and scalability challenges in Large Language and Vision-Language Models as World Models.

\section{Survey Methodology}
\label{sec:methodology}

This survey follows a structured multi-stage protocol to ensure coverage, consistency, and reproducibility in the study of Large Language and Vision-Language Models as World Models. The goal is to construct a representative corpus, systematically classify contributions, and synthesize findings along the dual taxonomy introduced in the main text.

\textbf{Stage 1: Data Collection.}
We collected candidate papers from arXiv, ACL Anthology, DBLP, Scopus, IEEE Xplore, SpringerLink, ScienceDirect, NeurIPS, ICML, ICLR, CVPR, ICCV, ECCV, RSS, CoRL, AAAI, IJCAI, and related AI and robotics venues (see Table~\ref{tab:sources}). Searches were conducted using combinations of keywords including \texttt{world model, predictive dynamics, latent state modeling, next-token prediction, autoregressive simulation, diffusion-based simulation, neuro-symbolic reasoning, object-centric representation, multimodal world modeling, embodied AI, counterfactual reasoning,} and \texttt{causal inference}. The initial query phase yielded approximately 1624 candidate papers.

\begin{table*}[t]
\centering
\caption{Primary sources used for collecting candidate papers on world models and related paradigms.}
\label{tab:sources}
\resizebox{\linewidth}{!}{
\begin{tabular}{ll}
\toprule
\textbf{Source Type} & \textbf{Venues / Repositories} \\
\midrule
Preprint Servers & arXiv, bioRxiv \\
Indexing Databases & DBLP, Scopus, Web of Science \\
Digital Libraries & IEEE Xplore, ACM Digital Library, SpringerLink, ScienceDirect \\
NLP Venues & ACL Anthology, EMNLP, NAACL \\
ML Conferences & NeurIPS, ICML, ICLR \\
Vision Conferences & CVPR, ICCV, ECCV \\
Robotics Venues & RSS, CoRL, ICRA, IROS \\
General AI Conferences & AAAI, IJCAI \\
AI Journals & JMLR, TMLR, IEEE Transactions on Artificial Intelligence, Other Machine Learning Journals \\
Vision \& Robotics Journals & TPAMI, IJCV, RA-L, Autonomous Robots \\
\bottomrule
\end{tabular}}
\end{table*}

\textbf{Stage 2: Deduplication and Metadata Cleaning.}
All retrieved records were merged and standardized. Duplicate entries, version overlaps, withdrawn papers, non-English manuscripts, inaccessible files, and workshop abstracts without full technical content were removed. After this stage, 1348 papers remained.

\textbf{Stage 3: Title Screening.}
Titles were screened for explicit relevance to world models, environment dynamics, latent state learning, predictive simulation, multimodal modeling, neuro-symbolic reasoning, or counterfactual inference. Clearly unrelated works were excluded. After this stage, 572 papers remained.

\textbf{Stage 4: Abstract Screening.}
Abstracts were reviewed to confirm the presence of a modeling contribution, including explicit representation learning, transition modeling, structured inference, or evaluation of predictive dynamics. Purely application-focused studies without methodological novelty were removed. After this stage, 344 papers remained.

\textbf{Stage 5: Full-Text Eligibility Assessment.}
The remaining papers were evaluated in full text. Inclusion required explicit modeling of environment state, dynamics, or structured predictive reasoning, rather than downstream task performance alone. Papers lacking formal architectural or representational contributions were excluded. After this stage, 167 papers remained.

\textbf{Stage 6: LLM and VLM Relevance Verification.}
We assessed whether each paper directly studied a language or vision-language foundation model, an autoregressive foundation model, or a generative model integrated with a language or vision backbone in a world-modeling role. We retained a paper when the model contributed to predictive state representation, environment dynamics, simulation, planning, or counterfactual prediction. We excluded papers in which an LLM/VLM served only as a text interface or perception module, and general world-model papers without a qualifying foundation-model connection. This final relevance check reduced the 167 papers passing full-text assessment to 137 papers for analysis (Table~\ref{tab:selection}). Non-LLM/VLM systems discussed elsewhere are explicitly treated as architectural contrast cases, not as members of the 137-paper LLM/VLM corpus.

\begin{table}[h!]
\centering
\caption{Summary of paper selection process.}
\label{tab:selection}
\resizebox{\linewidth}{!}{
\begin{tabular}{l r}
\toprule
\textbf{Stage} & \textbf{Papers} \\
\midrule
Initial retrieval & 1,624 \\
Deduplication and metadata cleaning & 1,348 \\
Title screening & 572 \\
Abstract screening & 344 \\
Full-text eligibility & 167 \\
LLM/VLM relevance verification & 137 \\
\bottomrule
\end{tabular}}
\end{table}

\textbf{Stage 7: Theoretical Coding.}
Each paper was categorized according to the theoretical taxonomy: pixel-space generative simulators, latent-space predictive architectures, neuro-symbolic or code-coupled world models, hybrid mixture-of-world-models, and autoregressive models as a foundational baseline. Classification was based on primary representational mechanism rather than application domain.

\textbf{Stage 8: Application Mapping.}
We additionally assigned each work to one or more application domains: autonomous driving, embodied robotics, interactive simulation and gaming, social and agentic simulation, and medical and biological systems. When models spanned multiple domains, all relevant contexts were recorded to preserve analytical completeness. 

\textbf{Curatorial Principles.}
To ensure analytical neutrality, papers were selected based on methodological contribution rather than reported benchmark performance. Emphasis was placed on works introducing new representations, transition operators, training objectives, or evaluation protocols. Disagreements in categorization were resolved through consensus review.

\textbf{Synthesis Strategy.}
Analysis proceeded along the dual taxonomy to decouple representation from application. This structure enabled controlled comparison across architectural families while examining domain-specific constraints independently. Quantitative trends were summarized descriptively, and qualitative insights were synthesized to highlight common design patterns, trade-offs, and open challenges in next-generation world models.

\subsection{Rationale and Analytical Role of the Dual Taxonomy}

The dual taxonomy is introduced as an organizational and analytical framework rather than an evaluative benchmark. Its purpose is to structure a rapidly growing and technically heterogeneous literature on Large Language and Vision-Language Models as World Models by separating representational design choices from deployment contexts. This separation clarifies that architectural mechanisms and application domains address different scientific questions and should not be conflated in comparative assessment.

The \textbf{Theoretical Taxonomy} organizes models according to their core representational and learning principles. Pixel-Space Generative Simulators prioritize explicit observation reconstruction and high-fidelity synthesis, typically operating in observable space. Latent-Space Predictive Architectures shift prediction into compressed embedding spaces, emphasizing state abstraction, temporal coherence, and scalability. Neuro-Symbolic and Code-Coupled World Models integrate structured representations, predicates, or executable programs to enhance causal consistency and interpretability. Autoregressive Models, including foundation LLMs and VLMs, are treated as implicit world models when next-token or next-token-like objectives induce internal predictive state representations. This theoretical grouping highlights how different modeling substrates encode dynamics, manage uncertainty, and support counterfactual simulation.

The \textbf{Application Taxonomy} categorizes deployments by environment type and interaction modality. Autonomous Driving emphasizes real-time perception, trajectory prediction, and safety-constrained decision-making. Embodied Robotics focuses on closed-loop control, action-conditioned prediction, and physical interaction. Interactive Simulation and Gaming examines controllable generative environments and latent action spaces. Social and Agentic Simulation addresses multi-agent reasoning, memory, and emergent collective behavior. This application-oriented structure enables comparison of how similar architectural principles manifest across distinct operational constraints and evaluation regimes.

Together, the dual taxonomy separates representation from deployment, allowing independent analysis of modeling paradigms and task environments. This design supports systematic comparison across architectural families while avoiding over-interpretation of performance differences that may stem from evaluation setting rather than intrinsic modeling capability. By making structural assumptions explicit, the taxonomy facilitates identification of shared challenges, such as state persistence, long-horizon consistency, and scalable multimodal grounding, across both theoretical and applied lines of work.

\section{Adoption of the Unified Mathematical Framework Across World Modeling Paradigms}
\label{sec:adoption_paradigms}

Under the unified framework introduced above, different world modeling paradigms can be understood as instantiations of the same underlying predictive structure, differing primarily in their choice of representation space, training objective, and constraints imposed on the transition operator. We outline how the base formulation adapts to each major class of world models.

The formalism in Section~3 provides a common interface for comparing otherwise different systems. In the subsections below, we specify each paradigm by its state space, transition operator, action interface, and decoder where one is present. Pixel-space models use observations as state; latent models predict compact representations; neuro-symbolic and programmatic systems constrain state or transitions with structured representations; hybrid systems couple multiple state spaces; and autoregressive models implement an implicit transition over tokenized context. These instantiations make the taxonomy analytically comparable rather than a list of model families.

\subsection{Pixel-Space Generative World Models}
Pixel-space generative simulators correspond to the setting in which the internal representation coincides with the observation space:
\begin{equation}
\mathcal{Z} \equiv \mathcal{O}.
\end{equation}
These models directly learn the predictive distribution:
\begin{equation}
P(o_{t+1} \mid o_{\le t}, a_t),
\end{equation}
typically using autoregressive transformers or diffusion-based generative processes. Although their internal computation often relies on latent variables, tokenized patches, or VAE-compressed spaces, their defining characteristic is that the prediction target is the future observation itself.

From the unified perspective, such models implicitly marginalize over latent environment states:
\begin{equation} \tiny
P(o_{t+1} \mid o_{\le t}, a_t)
= \int P(o_{t+1} \mid s_{t+1}) P(s_{t+1} \mid s_t, a_t)\, ds,
\end{equation}
without explicitly representing $s_t$ or a compact latent $z_t$. As a result, world dynamics are encoded implicitly in the generative weights and are evaluated through the coherence, physical plausibility, and temporal consistency of predicted observations. This design favors perceptual fidelity and generality, but provides limited inductive bias toward compact, persistent state representations.

\subsection{Latent-Space Predictive Architectures}
Latent world models introduce an explicit information bottleneck by learning a compact internal state:
\begin{equation}
z_t \in \mathbb{R}^d, \quad d \ll \dim(\mathcal{O}),
\end{equation}
and defining dynamics directly in latent space. A common training objective reconstructs future observations through a decoder:
\begin{equation}
\mathcal{L}
= \mathbb{E}\big[
\ell\big(h_\theta(g_\theta(z_t, a_t)), o_{t+1}\big)
\big],
\end{equation}
where the latent transition model $g_\theta$ captures environment dynamics and $h_\theta$ provides grounding to observation space.

Representation-predictive approaches, such as Joint Embedding Predictive Architectures (JEPA), instead avoid explicit reconstruction and optimize:
\begin{equation}
\mathcal{L}_{\text{JEPA}}
= \ell\big(g_\theta(z_t, a_t), \text{stopgrad}(z_{t+1})\big),
\end{equation}
encouraging $z_t$ to retain only information that is predictive of future latent states. Across variants, the central principle is predictive sufficiency: the learned latent state should preserve the information necessary for accurate long-horizon prediction and planning, while discarding observation-level detail that is irrelevant to dynamics.

\subsection{Neuro-Symbolic and Code-Coupled WMs}
Neuro-symbolic and programmatic approaches constrain the representation space to structured domains:
\begin{equation}
\mathcal{Z} \in \{\mathcal{G}, \mathcal{P}, \mathcal{C}\},
\end{equation}
where $\mathcal{G}$ denotes graph-based representations, $\mathcal{P}$ logical predicates or relational states, and $\mathcal{C}$ executable programs or simulators. In this setting, state transitions are governed by:
\begin{equation}
z_{t+1} = T(z_t, a_t),
\end{equation}
where the transition operator $T$ enforces logical consistency, physical laws, or procedural constraints. Neural components are often used to infer or ground symbolic states, while dynamics are explicitly structured and low-entropy. This design yields interpretable and verifiable world models, at the cost of reduced flexibility and higher modeling overhead.

\subsection{Hybrid and Mixture-of-World-Models}
Hybrid architectures combine multiple representations to balance perceptual realism, abstraction, and constraint satisfaction. These models maintain a set of interacting internal states:
\begin{equation}
z_t =
\left\{
z_t^{\text{pixel}},
z_t^{\text{latent}},
z_t^{\text{symbolic}}
\right\},
\end{equation}
with coupled transition dynamics:
\begin{equation}
z_{t+1}^{(i)}
= g_\theta^{(i)}\big(
z_t^{(i)}, a_t, \phi(z_t^{(-i)})
\big),
\end{equation}
where $\phi$ denotes cross-representation information exchange. Each component captures complementary structure: pixel-level states preserve perceptual detail, latent states support efficient planning and long-horizon prediction, and symbolic states impose explicit constraints.

From a probabilistic standpoint, hybrid models can be interpreted as factorized approximations to the true transition operator $P(s_{t+1} \mid s_t, a_t)$, with each factor encoding a distinct inductive bias. Training typically optimizes a multi-objective loss that jointly enforces perceptual accuracy, predictive consistency, and structural validity.

\subsection{Autoregressive Models}
\label{sec:ar-models}
Autoregressive architectures learn a conditional distribution $p_\theta(x_t \mid x_{<t})$ over discrete tokens. Although designed for language generation, there is now substantial mechanistic evidence that this objective induces internal representations encoding state, causality, and temporal dynamics, provided the training distribution is sufficiently structured.

\noindent \textbf{$\blacksquare$ Mechanistic Connection to the Transition Operator.}
Within the unified framework of $\S$~\ref{sec:math_unification_detailed}, next-token prediction can be interpreted as learning an implicit transition operator $\hat{g}_\theta$ over a tokenized state space. Formally, if we identify the token sequence $x_{<t}$ as a discretized encoding of latent state $z_t$, then the causal self-attention computation
\begin{equation}
\text{Attn}(Q,K,V) = \text{softmax}\!\left(\frac{QK^\top}{\sqrt{d_k}}\right)V
\end{equation}
aggregates historical context into a key-value memory and writes a new state vector, approximating the recurrent update $z_{t+1} \gets g_\theta(z_t, a_t)$. Each transformer layer refines this approximation, and the full forward pass corresponds to a multi-step latent rollout compressed into a single feedforward pass. The causal mask enforces the temporal ordering required by the Markov condition $P(s_{t+1} \mid s_t, a_t)$; without it, the model would be unable to respect the arrow of time.

This interpretation is not merely definitional. Probing studies demonstrate that trained LLMs encode structured latent states in their residual stream. The Othello-GPT experiment \cite{li2023othello} shows that a GPT-class model trained only on legal move sequences—without any board representation in the input—develops linear representations of board occupancy in intermediate layers, representations that support causal intervention: patching in a modified board state causes the model to predict moves consistent with the patched state rather than the observed sequence. Similar linear probing evidence is reported for more complex environments \cite{li2024emergentworldrepresentationsexploring,hazineh2023linearlatentworldmodels}. Text-based interactive fiction environments such as TextWorld \cite{cote2018textworld} similarly reveal that LLMs trained on sequential game transcripts track inventory state, room topology, and object affordances in a distributed but linearly decodable manner.

\noindent \textbf{$\blacksquare$ The Linguistic-Correlation vs.\ Physical-Causality Gap.}
Despite this evidence, a critical limitation remains: autoregressive objectives optimize for token-level prediction accuracy, not for causal fidelity. The model learns correlational structure present in training data; if that data reflects physical regularities, these regularities are captured, but confounded associations are equally reinforced. This asymmetry produces a systematic failure mode: models predict plausible-sounding next tokens that violate physical invariants such as mass conservation, object permanence, or counterfactual consistency \cite{núñezmolina2025tokenpredictionstripsworld}. The transition operator $\hat{g}_\theta$ approximated by attention is therefore best understood as a \emph{statistical} transition operator rather than a \emph{causal} one. Addressing this gap requires either causal pretraining objectives, explicit grounding to verifiable world states, or integration with symbolic constraints—motivating the hybrid architectures discussed in $\S$~\ref{sec:Theoretical-Taxonomy}.

Pretraining on unified image-text-action corpora partially closes this gap. Native unified VLMs trained jointly on visual generation and language modeling exhibit emergent behaviors—including consistent object tracking across frames and predictive depth of scene dynamics—not present when either modality is trained separately \cite{shi2025emergingpropertiesunifiedmultimodal,fan2025beyondlanguagemodelingmultimodal,wang2025emu35nativemultimodalmodels}. These models use a single autoregressive objective over interleaved visual and linguistic tokens, making them closer to the state-tracking formulation in $\S$~\ref{sec:adoption_paradigms}. LLM-based agents augmented with explicit world-model modules further reduce hallucination and improve long-horizon task success \cite{zhao2025worldmodellingimprovestlm,du2025bootstrappingworldmodelsdynamics,zhao2025fromwordtoworld,seo2025selfimprovingworldmodelling,liu2025imaginereasoningspace}.

\subsubsection{Cross-Paradigm Comparison}
Table~\ref{tab:paradigm-comparison} summarizes how the four main paradigms differ along six dimensions central to world modeling: representation controllability, causal grounding, long-horizon consistency, interpretability, compute cost, and planning support. We use H, M, and L as qualitative summaries of the capabilities supported by the cited mechanisms and evaluations, not as measured scores. Controllability refers to whether actions or interventions can directly alter predicted state; causal grounding refers to whether transitions are tied to explicit causal structure or intervention tests; long-horizon consistency refers to evidence across multi-step rollouts; interpretability refers to whether state and transition rules can be inspected; compute cost describes relative inference or training demands; and planning support refers to demonstrated use of predicted states for action selection. We assign a rating only when the cited literature provides relevant evidence, and use a range when results vary across implementations. These ratings summarize heterogeneous studies and should not be read as a controlled benchmark comparison.

\begin{table*}[h]
\centering
\caption{Qualitative comparison of world-model paradigms across six analytical dimensions. Ratings are relative: H = high, M = medium, L = low.}
\label{tab:paradigm-comparison}
\resizebox{\linewidth}{!}{
\begin{tabular}{lcccccc}
\toprule
\textbf{Paradigm} & \textbf{Controllability} & \textbf{Causal Grounding} & \textbf{Long-Horizon} & \textbf{Interpretability} & \textbf{Compute} & \textbf{Planning} \\
\midrule
Pixel-space generative   & L & L & L & L & H & L \\
Latent predictive (JEPA/RSSM) & M & M & M--H & L & M & M--H \\
Neuro-symbolic / programmatic & H & H & H & H & L--M & H \\
Autoregressive (LLM/VLM) & M & L--M & M & L & H & M \\
\bottomrule
\end{tabular}}
\end{table*}

Pixel-space models achieve the highest perceptual fidelity, but their dynamics are implicit in generative weights: they offer no explicit state variable $z_t$ for planning or counterfactual intervention. Latent predictive architectures trade fidelity for a compact, explicit $z_t$ with a differentiable transition operator $g_\theta$, enabling multi-step rollouts, but their latent space is learned without causal supervision and remains opaque to symbolic manipulation. Neuro-symbolic and programmatic systems provide the highest controllability and interpretability because their transition operators $T(z_t, a_t)$ are explicitly structured by predicates, graphs, or programs; the cost is reduced scalability and increased design overhead. Autoregressive LLMs and VLMs occupy an intermediate position: their self-attention mechanism implicitly encodes state transitions, and probing studies confirm structured internal representations, but their training objective (token-level cross-entropy) does not enforce causal invariance, creating the linguistic-correlation vs.\ physical-causality gap discussed in $\S$~\ref{sec:ar-models}. Across all paradigms, realism alone does not guarantee understanding, and abstraction alone sacrifices grounding. The field is therefore converging toward hybrid systems that combine generative perception, latent prediction, symbolic structure, and retrieval-based grounding.

\subsection{Combining Supervised and Unsupervised Learning in World Models}

Modern world models often integrate supervised and unsupervised learning to balance scalability, generalization, and task-specific guidance. Let $\mathbf{x}_{1:T}$ denote a sequence of observations and $\mathbf{a}_{1:T}$ the corresponding actions. Unsupervised objectives typically aim to learn latent dynamics $\mathbf{z}_t$ by predicting future representations:

\begin{equation}
\mathcal{L}_{\text{unsup}} = \sum_{t=1}^{T-1} \| f_\theta(\mathbf{z}_t, \mathbf{a}_t) - \mathbf{z}_{t+1} \|^2,
\end{equation}

where $f_\theta$ is the transition function in latent space. This can be learned from unlabeled video, text, or multimodal streams without requiring task-specific labels.

Supervised signals, when available, complement unsupervised dynamics by aligning latent states $\mathbf{z}_t$ with interpretable variables or task outcomes $y_t$:

\begin{equation}
\mathcal{L}_{\text{sup}} = \sum_{t=1}^{T} \ell(g_\phi(\mathbf{z}_t), y_t),
\end{equation}

where $g_\phi$ maps latent states to supervised targets and $\ell(\cdot)$ is a suitable loss (e.g., cross-entropy or MSE).  

The combined objective becomes:

\begin{equation}
\mathcal{L} = \mathcal{L}_{\text{unsup}} + \lambda \, \mathcal{L}_{\text{sup}},
\end{equation}

with $\lambda$ controlling the balance between unsupervised dynamics learning and task-guided supervision. This framework naturally generalizes to reinforcement or hybrid neuro-symbolic settings, where $\mathcal{L}_{\text{sup}}$ may encode policy rewards, symbolic constraints, or verification signals.

By explicitly combining unsupervised representation learning with complementary supervised objectives, world models can scale from raw observations while maintaining task relevance, interpretability, and planning capabilities.

\section{Large Language and Vision-Language Models as World Models} \label{sec:LLMasWM}

\subsection{Conceptual Definition}
In this survey, an LLM/VLM-based world model is a system in which a language or vision-language foundation model supplies or materially shapes an internal predictive state, a transition prediction, or a simulation used for planning or counterfactual reasoning. A model does not qualify solely because it describes a world, answers questions about an image, or converts instructions into actions. When an LLM/VLM provides only perception, language grounding, or planning around a separate dynamics model, we label that role explicitly rather than treating the whole system as an LLM/VLM transition model.

\subsection{How LLMs and VLMs Function as World Models}
Autoregressive LLMs learn next-token prediction over large corpora, which induces internal representations capturing statistical regularities, temporal dependencies, and latent structure. When extended to multimodal inputs, VLMs incorporate visual tokens or cross-attention mechanisms, enabling joint modeling of perceptual observations and language. In interactive settings, these models can condition on prior observations, actions, and external memory, thereby forming a closed-loop predictive system. Through large-scale pretraining and instruction alignment, they acquire the ability to represent entities, relations, and state transitions, which are essential components of internal simulation.

From an architectural perspective, world-model behavior emerges when the model approximates a transition operator in latent space. In language-only settings, this transition corresponds to sequential prediction over symbolic state descriptions. In multimodal settings, it extends to joint state representations that integrate textual, visual, and sometimes temporal signals. Diffusion-based generative models integrated with language or vision backbones further contribute by modeling structured data distributions, supporting stochastic simulation and counterfactual sampling.

\subsection{Mathematical Connection to World Models}
As described in Section \ref{sec:math_unification_detailed}, formally, a world model can be described as a learned approximation of environment dynamics:
\begin{equation}
    p_\theta(s_{t+1} \mid s_t, a_t),
\end{equation}

where $s_t$ denotes the latent state and $a_t$ denotes actions. In foundation-model-based systems, $s_t$ is not explicitly defined but is implicitly represented in hidden activations, embedding spaces, or multimodal token sequences. Autoregressive LLMs can be interpreted as modeling:
\begin{equation}
p_\theta(x_{t} \mid x_{<t}),
\end{equation}
which corresponds to learning a transition over a tokenized state representation. When extended to multimodal inputs, the model approximates:
\begin{equation}
p_\theta(x_{t} \mid x_{<t}, v),
\end{equation}
where $v$ represents visual or other sensory context. Under this framing, the model acts as a latent simulator, mapping histories to predictive distributions over future observations.

The connection to classical world models lies in three properties. First, state persistence arises from recurrent context windows and memory mechanisms. Second, counterfactual reasoning corresponds to conditional generation under alternative prompts or actions. Third, stochastic sampling from the learned distribution enables internal simulation of multiple future trajectories. Thus, LLMs and VLMs can be viewed as implicit probabilistic simulators operating in high-dimensional embedding spaces.

\subsection{Scope and Relevance Criteria}
Because the scope of this survey is \emph{Large Language and Vision-Language Models as World Models}, we introduced an additional relevance check to ensure alignment with foundation-model-based approaches. Works were retained only if they directly involved LLMs, multimodal LLMs, Vision-Language Models, autoregressive foundation models, diffusion-based generative models integrated with language or vision backbones, foundational strategies derived from LLM/VLM development paradigms, or architectures explicitly extending these systems toward world modeling. This criterion ensures conceptual coherence with the survey title and prevents dilution with general world modeling literature that does not rely on large-scale foundation models.\\
We distinguish four roles when coding systems: backbone, where the LLM/VLM supplies the predictive state or transition; planner, where it plans over a separate world model; grounding module, where it provides perception or language grounding to a separate dynamics model; and contrast case, where a non-LLM/VLM system is included only for architectural comparison.

\subsection{Implications for World Modeling Research}
Viewing LLMs and VLMs as world models reframes evaluation, architecture design, and training objectives. It shifts emphasis from surface-level generation quality toward latent state consistency, temporal coherence, and action-conditioned prediction. It also motivates hybrid systems that combine autoregressive reasoning, multimodal grounding, symbolic constraints, and generative modeling. Within this unified perspective, foundation models serve as scalable approximators of environment dynamics, forming a bridge between representation learning, simulation, and interactive intelligence.

\section{More Details on Joint Embedding Predictive Architectures (JEPA)} \label{sec:jepa-apx}

Joint Embedding Predictive Architectures (JEPA) define a class of latent predictive models that learn to forecast future representations rather than reconstruct raw observations. By operating in embedding space, JEPA avoids pixel-level generation and instead optimizes predictive sufficiency, enabling scalable learning of structured, semantically meaningful state abstractions. This formulation emphasizes invariance, temporal coherence, and object-level reasoning, positioning JEPA as a foundational paradigm within latent-space world modeling. Table \ref{tab:jepa} outlines different JEPA approaches.

\begin{table*}[t]
\centering
\caption{Overview of Joint Embedding Predictive Architectures (JEPA) variants and their key characteristics.}
\label{tab:jepa}
\resizebox{\linewidth}{!}{
\begin{tabular}{ p{2cm} p{8cm} p{7cm}}
\toprule
\textbf{Category} & \textbf{Model Variants} & \textbf{Key Contribution} \\
\midrule
Core Vision Architectures 
& I-JEPA \cite{assran2023selfsupervisedlearningimagesjointembedding}, V-JEPA \cite{bardes2024vjepa}, V-JEPA 2 \cite{assran2025vjepa2selfsupervisedvideo}, V-JEPA 2-AC 
& Masked embedding prediction for images and videos; spatiotemporal reasoning and action conditioning \\
\cmidrule{2-3}
& C-JEPA \cite{mo2024connecting}, Causal-JEPA \cite{nam2026causaljepalearningworldmodels}, DSeq-JEPA \cite{he2026dseqjepadiscriminativesequentialjointembedding}, MC-JEPA \cite{bardes2023mcjepajointembeddingpredictivearchitecture}, CNN-JEPA \cite{Kalapos2024CNNJEPASP}
& Stabilization, causal inference, sequential attention, motion-content modeling, and CNN adaptation \\
\midrule
Multimodal \& Language Integration 
& VL-JEPA \cite{chen2026vljepajointembeddingpredictive}, JEPA-T \cite{wan2025jepatjointembeddingpredictivearchitecture}, TI-JEPA \cite{vo2025tijepainnovativeenergybasedjoint}, LLM-JEPA \cite{huang2026llmjepa}
& Joint vision-language embeddings, non-autoregressive text prediction, and integration with LLM reasoning \\
\midrule
Sequential, Control \& Embodied Settings 
& ACT-JEPA \cite{vujinovic2025actjepanoveljointembeddingpredictive}, TS-JEPA \cite{ennadir2025jointembeddingstemporal}, T-JEPA \cite{thimonier2025tjepaaugmentationfreeselfsupervisedlearning}, seq-JEPA \cite{ghaemi2026seqjepaautoregressivepredictivelearning}
& Action-conditioned prediction, time-series modeling, invariant sequence learning, and policy-relevant representations \\
\midrule
Domain-Specific Extensions 
& ECG-JEPA \cite{kim2024learninggeneralrepresentation12lead}, Signal-JEPA \cite{GueMorTan24}, HEP-JEPA \cite{bardhan2025hepjepafoundationmodelcollider}
& Physiological signals and scientific data modeling (e.g., healthcare, physics) \\
\cmidrule{2-3}
& Audio-JEPA \cite{tuncay2025audiojepajointembeddingpredictivearchitecture}, Stem-JEPA \cite{riou2024stemjepajointembeddingpredictivearchitecture}
& Audio and music representation learning \\
\cmidrule{2-3}
& 3D-JEPA \cite{hu20243djepajointembeddingpredictive}, Point-JEPA \cite{saito2025pointjepajointembeddingpredictive}, AD-L-JEPA \cite{zhu2025selfsupervisedrepresentationlearningjoint}, SAR-JEPA \cite{Li2023PredictingGI}
& 3D spatial reasoning, LiDAR dynamics, and radar signal prediction \\
\midrule
Theoretical \& Generative Extensions 
& LeJEPA \cite{balestriero2025lejepaprovablescalableselfsupervised}, D-JEPA \cite{chen2025denoisingjointembeddingpredictivearchitecture}, N-JEPA \cite{qiu2025improvingjointembeddingpredictive}
& Theoretical guarantees, collapse prevention, and integration with diffusion/flow-based generative modeling \\
\bottomrule
\end{tabular}}
\end{table*}

\noindent \textbf{$\blacksquare$ Core Vision Architectures.}
I-JEPA \cite{assran2023selfsupervisedlearningimagesjointembedding} introduces masked prediction over large semantic regions, learning image representations by inferring abstract embeddings instead of pixels. V-JEPA \cite{bardes2024vjepa} extends this principle to video, using spatiotemporal masking to capture motion dynamics and object persistence from unlabeled data, while V-JEPA 2 \cite{assran2025vjepa2selfsupervisedvideo} and V-JEPA 2-AC scale this approach to large corpora and incorporate action-conditioned prediction. Variants such as C-JEPA \cite{mo2024connecting} integrate regularization strategies to stabilize embeddings, Causal-JEPA \cite{nam2026causaljepalearningworldmodels} uses counterfactual reasoning, DSeq-JEPA \cite{he2026dseqjepadiscriminativesequentialjointembedding} introduces sequential attention-based prediction, and MC-JEPA \cite{bardes2023mcjepajointembeddingpredictivearchitecture} jointly models motion and semantic content. CNN-JEPA \cite{Kalapos2024CNNJEPASP} adapts the framework to convolutional architectures, demonstrating that predictive embedding learning is not restricted to transformer backbones.

\noindent \textbf{$\blacksquare$ Multimodal and Language Integration.}
JEPA has been extended to multimodal settings where vision and language are jointly modeled. VL-JEPA \cite{chen2026vljepajointembeddingpredictive} replaces autoregressive text generation with direct prediction of continuous language embeddings, reducing inference latency while preserving semantic grounding. Related frameworks such as JEPA-T \cite{wan2025jepatjointembeddingpredictivearchitecture} and TI-JEPA \cite{vo2025tijepainnovativeenergybasedjoint} unify text and visual representations through cross-modal attention, while LLM-JEPA \cite{huang2026llmjepa} integrates large language models with predictive embedding objectives, bridging autoregressive reasoning and latent world modeling.

\noindent \textbf{$\blacksquare$ Sequential, Control, and Embodied Settings.}
Beyond static perception, JEPA variants model temporal and action-conditioned dynamics. ACT-JEPA \cite{vujinovic2025actjepanoveljointembeddingpredictive} combines self-supervised learning with imitation to predict structured action-observation sequences, enabling policy-relevant representations. TS-JEPA \cite{ennadir2025jointembeddingstemporal} and T-JEPA \cite{thimonier2025tjepaaugmentationfreeselfsupervisedlearning} extend the framework to time-series forecasting under noise and irregular sampling, while seq-JEPA \cite{ghaemi2026seqjepaautoregressivepredictivelearning} learns invariant and equivariant sequence representations for future state prediction. These approaches demonstrate the applicability of JEPA to control, trajectory modeling, and embodied decision-making.

\noindent \textbf{$\blacksquare$ Domain-Specific Extensions.}
The predictive embedding paradigm generalizes across modalities and scientific domains. ECG-JEPA \cite{kim2024learninggeneralrepresentation12lead} and Signal-JEPA \cite{GueMorTan24} apply JEPA to physiological signals for tasks such as arrhythmia detection, while HEP-JEPA \cite{bardhan2025hepjepafoundationmodelcollider} models particle interactions in high-energy physics. Audio-JEPA \cite{tuncay2025audiojepajointembeddingpredictivearchitecture} and Stem-JEPA \cite{riou2024stemjepajointembeddingpredictivearchitecture} extend the framework to sound and music, and 3D-JEPA \cite{hu20243djepajointembeddingpredictive} and Point-JEPA \cite{saito2025pointjepajointembeddingpredictive} operate on spatial point clouds. In autonomous systems, AD-L-JEPA \cite{zhu2025selfsupervisedrepresentationlearningjoint} models LiDAR-based spatial dynamics, and SAR-JEPA \cite{Li2023PredictingGI} addresses radar signal prediction under noise.

\noindent \textbf{$\blacksquare$ Theoretical and Generative Extensions.}
Recent work refines the theoretical foundations of JEPA. LeJEPA \cite{balestriero2025lejepaprovablescalableselfsupervised} introduces principled regularization to prevent embedding collapse, replacing heuristic constraints with formal guarantees. Hybrid variants such as D-JEPA \cite{chen2025denoisingjointembeddingpredictivearchitecture} and N-JEPA \cite{qiu2025improvingjointembeddingpredictive} integrate diffusion or flow-based generative processes with predictive embedding learning, combining representation-level prediction with generative modeling capabilities.

Across these variants, JEPA consistently trades pixel-level fidelity for structured latent prediction, improving scalability, robustness, and abstraction. The framework demonstrates that world modeling can emerge from predictive representation learning without explicit reconstruction, though challenges remain in aligning latent dynamics with physical causality and long-horizon consistency.

\begin{table*}[t]
\centering
\caption{Structural grouping of symbolic, neuro-symbolic, programmatic, and hybrid world models according to their state representation and transition mechanism.}
\label{tab:structure-groups}
\small
\begin{tabularx}{\textwidth}{
    >{\raggedright\arraybackslash}p{0.18\textwidth}
    >{\raggedright\arraybackslash}p{0.23\textwidth}
    >{\raggedright\arraybackslash}X
    >{\raggedright\arraybackslash}p{0.22\textwidth}
}
\toprule
\textbf{Subgroup} &
\textbf{State representation} &
\textbf{Transition mechanism} &
\textbf{Examples} \\
\midrule

Symbolic world representations &
Predicates or planning domains such as PDDL &
An LLM or vision language model may generate, ground, or refine the symbolic representation; transitions are defined by learned or specified symbolic operators and domain rules &
Text2World, Pixels-to-Predicates, SWAP \\

\addlinespace

Neuro-symbolic hybrids &
Predicates, graphs, or symbolic knowledge grounded or complemented by neural models &
Neural or language models infer symbolic state information, while symbolic operators, learned rules, or executable constraints structure prediction and planning &
WorldCloner, VisualPredicator, WALL-E 2.0 \\

\addlinespace

Programmatic and simulator-coupled world models &
Executable programs, programmatic laws, or simulator parameters &
A model synthesizes or updates executable code or parameters, and program execution or an external simulator computes state transitions &
WorldCoder, OneLife, ProgGen, LLMPhy \\

\addlinespace

Hybrid representation mixtures &
Multiple coupled representations, such as pixel, latent, and object-factorized states &
Information from complementary representation spaces is combined or exchanged for prediction, planning, or control &
Object-centric world models, MoWM \\

\bottomrule
\end{tabularx}
\end{table*}

\section{Extended Challenges in World Models}
\label{sec:appendix_challenges}

World models face a range of structural and system-level challenges that limit their reliability, scalability, and deployment in real-world settings.

\noindent \textbf{$\blacksquare$ Cross-Domain Analysis.}
Despite surface differences, the four domains share a set of transferable modeling assumptions and reveal a set of domain-specific bottlenecks.

\textit{Transferable assumptions.} Action conditioning, structured latent state, and memory mechanisms improve performance across all four domains. Latent rollouts computed by RSSM-style models in robotics transfer directly to gaming and driving when the action space is compatible. Self-supervised pretraining objectives from JEPA—spatiotemporal masking and predictive embedding—generalize from autonomous driving sensors to robotic manipulation and even social agent representation.

\textit{Universal evaluation criteria.} State-tracking accuracy under counterfactual interventions, long-horizon rollout divergence rate, and physical invariant preservation (mass, occlusion, object permanence) are meaningful metrics across all domains. Current benchmarks fragment evaluation along domain-specific lines, which obscures these shared dimensions and makes cross-architecture comparison unreliable.

\textit{Domain-specific bottlenecks.} Autonomous driving is bottlenecked by geometric fidelity and real-time latency under sensor noise. Embodied robotics is bottlenecked by action-conditioned data scarcity and sim-to-real transfer. Interactive gaming is bottlenecked by controllable long-horizon coherence in open-ended environments. Social simulation is bottlenecked by theory-of-mind modeling and multi-agent scalability beyond hundreds of agents.

These observations suggest that the most productive near-term direction is developing \emph{shared evaluation protocols} that measure state-tracking and causal consistency independently of perceptual realism, enabling meaningful cross-domain and cross-architecture comparison. These shared criteria support cross-domain comparison, while the application-specific bottlenecks explain why a single benchmark or architecture rating cannot stand in for performance in every deployment setting. Medical and biological systems remain an underexplored direction in this survey rather than a fifth application domain developed in the main taxonomy.

\noindent \textbf{$\blacksquare$ Inference Latency.}
Large LLMs and diffusion-based simulators often fail to meet real-time constraints required in embodied systems. Robotic control typically requires sub-100\,ms response times, whereas cloud-based inference pipelines can exceed 500\,ms \cite{10819383}. Although compression, distillation, and edge-cloud co-design reduce latency, maintaining predictive fidelity under strict timing constraints remains unresolved.

\noindent \textbf{$\blacksquare$ Hallucination and Counterfactual Consistency.}
World models must generate hypothetical future states for planning, making controlled hallucination necessary. The challenge lies in ensuring physical plausibility and environmental consistency while preserving generative flexibility \cite{yang2025eligibilityllmscounterfactualreasoning}. Current approaches lack principled mechanisms to constrain counterfactual rollouts under real-world dynamics.

\noindent \textbf{$\blacksquare$ Data Scarcity and Action Alignment.}
Supervised embodied datasets are limited due to high collection cost and safety constraints. Unsupervised approaches such as Genie-style video-based learning infer latent dynamics from large-scale unlabeled corpora \cite{bruce2024geniegenerativeinteractiveenvironments}, but aligning inferred latent actions with true causal interventions remains an open problem.

\noindent \textbf{$\blacksquare$ Security and Safety.}
When world models are deployed in physical systems, vulnerabilities such as trojan and backdoor attacks can induce unsafe or adversarial behaviors. Vision-language robotic systems are particularly susceptible to covert manipulation, highlighting the need for robust, security-aware training and deployment protocols \cite{Wang2024TrojanRobotPB}.

\noindent \textbf{$\blacksquare$ Evaluation Limitations.}
Standard pixel-level or likelihood-based metrics fail to capture causal reasoning, temporal coherence, and action-conditioned prediction. Semantics-aware evaluators such as UNIVERSE \cite{hendriksen2025adapting} and relational benchmarks like Open-World Scene Graph Generation \cite{dutta2025open} provide improved assessment. Broader benchmarks including EWOK \cite{ivanova2025elementsworldknowledgeewok} and MMWorld \cite{he2024mmworldmultidisciplinemultifacetedworld} reveal persistent gaps in multimodal world understanding, motivating multidimensional evaluation protocols.

\noindent \textbf{$\blacksquare$ Benchmark Fragmentation.}
Existing evaluation suites remain fragmented across modalities and tasks. Systems such as WorldSimBench \cite{qin2024worldsimbench}, WorldScore \cite{duan2025worldscore}, VBench \cite{huang2024vbench}, VBench-2.0 \cite{zheng2025vbench}, and T2V-CompBench \cite{sun2025t2v} focus on specific aspects of generative or simulation quality, but lack unified standards for assessing state tracking, causality, and long-horizon prediction.

\noindent \textbf{$\blacksquare$ Long-Horizon Consistency.}
Maintaining coherent predictions over extended temporal horizons remains difficult. Error accumulation in latent rollouts leads to drift, degraded state representations, and failure in planning scenarios, particularly in partially observable environments.

\noindent \textbf{$\blacksquare$ State Persistence and Memory.}
World models require persistent internal representations to track entities, objects, and interactions over time. Current architectures often rely on limited context windows or implicit memory, which constrains their ability to maintain consistent world states across long sequences.

\noindent \textbf{$\blacksquare$ Multimodal Alignment.}
Integrating vision, language, and action modalities introduces alignment challenges, as representations learned from different data sources may not share consistent semantics or temporal structure. Misalignment degrades both prediction accuracy and interpretability.

\noindent \textbf{$\blacksquare$ Scalability vs. Interpretability Trade-off.}
Highly scalable neural architectures often sacrifice interpretability, while structured or symbolic approaches improve transparency at the cost of increased design complexity. Balancing these competing objectives remains a central challenge in world model development.

\section{Reflections and Future Outlook}
\label{sec:appendix_outlook}

Advancing world models requires coordinated progress across representation, learning, robustness, and evaluation, particularly in the context of Large Language and Vision-Language Models.

\subsection{Reflections and Future Outlook}

\noindent \textbf{$\blacksquare$  Causal pretraining objectives.} Current autoregressive objectives minimize token-level cross-entropy, which is a necessary but not sufficient condition for causal world modeling. A concrete open question is: \textit{Can an auxiliary objective—e.g., do-calculus consistency loss or counterfactual invariance regularization—be integrated into standard next-token training at scale without prohibitive compute overhead?} The trade-off is between added gradient computation and the degree to which the learned transition operator $\hat{g}_\theta$ generalizes under intervention rather than under distributional shift alone.

\noindent \textbf{$\blacksquare$ Latent state standardization.} Pixel-space models, JEPA variants, and autoregressive LLMs all learn internal state representations, but these are incompatible across architectures, preventing modular composition. A concrete direction is defining a \emph{world state interface}: a shared latent format with documented dimensionality, temporal resolution, and grounding protocol, enabling a JEPA encoder to supply $z_t$ to an LLM-based planner. The trade-off is between representational expressivity and interoperability.

\noindent \textbf{$\blacksquare$ Evaluation beyond pixel metrics.} The most critical near-term bottleneck is evaluation. Existing benchmarks measure generation quality (FID, SSIM) or task success rates, neither of which captures state-tracking accuracy or causal consistency under counterfactual interventions. Developing an \emph{intervention benchmark}—where ground-truth outcomes of $do(a_t)$ operations are known—is a prerequisite for distinguishing genuine world modeling from correlational sequence prediction. The trade-off is between benchmark construction cost and the specificity of what the benchmark measures.

\noindent \textbf{$\blacksquare$ Scalable neuro-symbolic grounding.} Programmatic world models achieve the highest controllability and interpretability but do not scale to open-domain visual inputs. A concrete research direction is \emph{differentiable predicate induction}: learning symbolic transition rules jointly with neural perception so that the structured transition operator $T(z_t, a_t)$ is discoverable from data rather than hand-specified. The trade-off is between the expressivity of learned predicates and the difficulty of gradient propagation through discrete symbolic structures.

\noindent \textbf{$\blacksquare$ Hybrid Architectures.}
Future systems are likely to integrate neural generative models with symbolic or structured constraints to improve causal consistency and controllability. Neuro-symbolic approaches and code-coupled models demonstrate that combining learned representations with explicit structure enhances interpretability and planning reliability, while preserving the flexibility of generative models \cite{xiong2025deliberatereasoninglanguagemodels, tang2024worldcoder}.

\noindent \textbf{$\blacksquare$ Scalable Self-Supervised Learning.}
Efficient learning from large-scale unlabeled data remains central to overcoming data bottlenecks. Video-based self-supervised approaches, including generative interactive environments such as Genie, show that latent dynamics can be learned without explicit supervision, enabling scalable acquisition of world knowledge \cite{bruce2024geniegenerativeinteractiveenvironments}. Continued progress in multimodal pretraining is expected to further improve generalization and transfer.

\noindent \textbf{$\blacksquare$ Robustness and Security-Aware Design.}
As world models are deployed in safety-critical settings, robustness to adversarial perturbations and backdoor attacks becomes essential. Empirical evidence of vulnerabilities in vision-language robotic systems highlights the need for security-aware training, verification, and deployment pipelines \cite{Wang2024TrojanRobotPB}. Incorporating robustness objectives into model design remains an open research direction.

\noindent \textbf{$\blacksquare$ Multimodal and Causal Evaluation.}
Reliable assessment requires evaluation frameworks that capture temporal coherence, causal reasoning, and counterfactual validity. Emerging benchmarks such as UNIVERSE \cite{hendriksen2025adapting}, Open-World Scene Graph Generation \cite{dutta2025open}, EWOK \cite{ivanova2025elementsworldknowledgeewok}, and MMWorld \cite{he2024mmworldmultidisciplinemultifacetedworld} highlight limitations of existing metrics and motivate multidimensional evaluation protocols.

\noindent \textbf{$\blacksquare$ Long-Horizon Prediction and Memory.}
Improving long-horizon consistency requires architectures that maintain persistent state representations and mitigate error accumulation during rollout. Advances in latent state modeling and memory mechanisms are critical for stable multi-step prediction and planning.

\noindent \textbf{$\blacksquare$ Integration with Foundation Models.}
A key direction is the tighter integration of world modeling objectives with large-scale foundation models, particularly LLMs and VLMs. While autoregressive transformers exhibit emergent reasoning capabilities, extending them with explicit dynamics modeling remains necessary for robust physical and interactive reasoning \cite{thomas2025worldmodels}.

Collectively, these directions position world models as increasingly scalable, robust, and systematically evaluated systems, capable of supporting embodied intelligence and complex multimodal interaction in real-world environments.

\end{document}